%% file: main.tex
\documentclass[11pt]{article}
\usepackage[T1]{fontenc}
\usepackage{lmodern,tgschola,microtype,amsmath,amssymb,amsthm,booktabs,tabularx}
\usepackage[letterpaper,textwidth=6.05in,top=1.0in,bottom=1.02in,headheight=15pt,headsep=17pt]{geometry}
\ifdefined\pdfxform

\fi
\usepackage[backend=biber,style=numeric-comp,sorting=none,giveninits=true,
  maxbibnames=99,doi=false,url=false,isbn=false]{biblatex}
\renewcommand*{\bibfont}{\normalfont\small}
\AtBeginBibliography{\raggedright}
\DeclareFieldFormat*{title}{\iffieldundef{doi}
  {\href{\thefield{url}}{#1}}{\href{https://doi.org/\thefield{doi}}{#1}}}
\usepackage{float,titlesec}
\usepackage[linkcolor=black,citecolor=black,urlcolor=black,hidelinks,pdfauthor={Maximus Powers}]{hyperref}
\usepackage{graphicx}
\usepackage{enumitem,tikz,longtable}
\usetikzlibrary{shapes.geometric,patterns,calc}
\usepackage{adjustbox,caption,fancyhdr}
\makeatletter
\newcommand{\recordsectiontop}[2]{%
  \ifnum#2>\number\dimexpr 695pt\relax
    \global\@namedef{sectiontop@#1}{1}%
  \fi}
\newcommand{\sectionposition}{\pdfsavepos
  \write\@auxout{\string\recordsectiontop{\thepage}{\the\pdflastypos}}}
\newcommand{\runningsection}{%
  \ifcsname sectiontop@\thepage\endcsname
    \FirstMark{2e-left}%
  \else
    \TopMark{2e-left}%
  \fi}
\makeatother
\titleformat{\section}[block]{\centering\large\scshape}{\thesection.}{.55em}{}[\sectionposition]
\titleformat{\subsection}[hang]{\normalsize\itshape}{\thesubsection.}{.55em}{}
\titlespacing*{\section}{0pt}{2ex plus .5ex}{1.2ex}
\titlespacing*{\subsection}{0pt}{1.8ex plus .5ex}{.8ex}
\renewenvironment{abstract}
  {\begin{quotation}\small\noindent\textsc{Abstract.}\enspace\ignorespaces}
  {\end{quotation}}
\makeatletter
\renewcommand{\maketitle}{%
  \thispagestyle{plain}%
  \begin{center}
    {\LARGE\@title\par}\vspace{.65em}
    {\normalsize\scshape\@author\par}\smallskip
    {\small\@date\par}\vspace{.4em}
    \rule{4em}{.4pt}
  \end{center}}
\makeatother
\defbibheading{bibliography}[\refname]{\section*{#1}\markboth{#1}{}}
\newcommand{\leanname}[1]{{\small\nolinkurl{#1}}}
\setlist[enumerate]{leftmargin=*,itemsep=.25em,topsep=.4em}
\newtheorem{theorem}{Theorem}
\newtheorem{lemma}{Lemma}
\newtheorem{prop}{Proposition}
\newtheorem{corollary}{Corollary}
\newcommand{\R}{\mathbb R}
\newcommand{\s}{\sigma}

\newcounter{claim}[section]
\renewcommand{\theclaim}{\thesection.\arabic{claim}}
\newcommand{\resultparagraph}[2]{\paragraph*{\refstepcounter{claim}\label{#1}Claim \theclaim.\enspace #2}}
\hypersetup{pdftitle={The Behavioral Fingerprint: A Meta Universal Approximation Theorem}}
\newcommand{\Eo}{E_{\mathrm{obs}}}
\newcommand{\Er}{E_{\mathrm{rep}}}
\newcommand{\Es}{E_{\mathrm{sel}}}
\newcommand{\op}{\mathrm{op}}
\newcommand{\Lip}{\operatorname{Lip}}
\newcommand{\BB}{\mathcal B}
\newcommand{\Loss}{\mathcal E}
\newcommand{\PP}{\mathcal P}
\newcommand{\dd}{d_\eta}
\newcommand{\Tp}{^{\mathsf T}}
\newcommand{\RR}{\mathcal R}
\newcommand{\sel}{E_{\mathrm{sel}}(\RR)}
\title{The Behavioral Fingerprint\\[3pt]\large A Meta Universal Approximation Theorem}
\author{Maximus Powers}
\date{December 2026}
\begin{document}
\vspace*{-24pt}
\maketitle
\begingroup
\setlength{\leftmargini}{1.75em}
\begin{abstract}\fontsize{9.5}{10.8}
    \setlength{\parfillskip}{0pt plus .75\linewidth}\selectfont
Neural networks learn geometric representations of data. Can this relationship be reversed? Can the activations elicited by data of known structure organize neural networks into a shared weight space across architectures and modalities?

In category theory, the Yoneda lemma implies that an object is determined up to isomorphism by the structure of its relationships with all objects in its category. How much of a neural network can similarly be determined by its relationships with a finite set of shared probes? Together, these relationships form a behavioral fingerprint. I characterize when behavioral convergence forces the representational alignment envisioned by the Platonic Representation Hypothesis, and when that shared geometry in turn determines behavior.

Classical universal approximation establishes when suitable weights exist for individual functions. I prove a Meta Universal Approximation Theorem characterizing when a hypernetwork can continuously generate executable weights from behavioral fingerprints. Surprisingly, under the stated assumptions, this universal capability is equivalent to the ability to continuously generate weights for arbitrary finite mixtures of behaviors to any accuracy.

The resulting bounds characterize the information and architectural constraints governing behavior-based weight reconstruction and editing. They establish when finite observations suffice to reconstruct infinite families of neural networks and when no amount of training data, optimization, or hypernetwork capacity can overcome the limits of reconstruction.

These results establish a mathematical framework for determining, before training begins, what can be achieved through behavior-based weight-space learning and what cannot.
\end{abstract}
\endgroup

\section{When the models become the data}

A neural network can measure the similarity of two images. How well can
two images measure the similarity of two neural networks?

Give each network a row in a table and each image a column. Enter
the probability assigned to the label \emph{cat}. Read down a column
and the networks give coordinates for an image. Read across a row
and the images give coordinates for a network.

Each row is a \emph{behavioral fingerprint}, the effect of one model
on a specified set of probes. Score it against labels or compare it
with other rows, even across architectures and, with matched probes,
across modalities.

Now keep only the rows. Given one model's fingerprint, how closely can
a second model approximate and reproduce the behavior of the first?

Replace images by directions in the plane. A network projects a unit
vector \(x\) onto a hidden unit vector \(u\) and squares the result,
\(f_u(x)=(u\Tp x)^2\). Probe in two directions \(45^\circ\) apart.
The Euclidean distance between fingerprints equals the largest
difference between functions on the whole circle. Two numbers determine
every answer the network will ever give.

Can a continuous rule turn those two numbers into weights for one square?
The best worst-case error is one. Returning zero does just as well.
Allow two squares and the error drops to zero.

A neural network's learned behavior is itself an object from which
another network can learn. Policy fingerprints~\cite{harb2020pen}, recurrent network
emulators~\cite{herrmann2024probing} and the Model Atlas~\cite{horwitz2025atlas}
put it to work. I bring these uses together in one question.
\emph{When can a fingerprint stand in for the model that made it?}

\clearpage
The Yoneda lemma~\cite{yoneda} says that the maps into an object,
with their rules of composition, determine it up to isomorphism.
For interpretation, a finite panel suffices if it separates every
pair that the property of interest distinguishes. For a scalar score,
the panel need only separate pairs too far apart for a common answer.

\newcommand{\editexamples}{Proposition~\ref{prop:copy-edit}}
\input{01_figure}

\paragraph{Which probes matter?}
To replace \((u,v)\) by \((q,v)\) in Figure~\ref{fig:lift}, read
only \(v\) once \(q\) is given. To edit the original by adding
\((q-u,0)\), read only \(u\). Keeping the model reverses which
probe to buy (Sections~\ref{sec:pairs} and~\ref{sec:edit}).

\paragraph{Where does a model belong?}
Distances to reference models make a library searchable without
decoding weights. Section~\ref{sec:storage} bounds the effect of
compression, noise and uncertainty in matching probes across modalities.

\paragraph{What does agreement reveal?}
The Platonic Representation Hypothesis~\cite{platonic} suggests that
independent learners converge on a shared geometry. When do similar
answers force similar hidden geometry? The two probes recover every
hidden inner product. Yet \(u=\pm e_1\) agree on every input. Add
one to the hidden activation at \(e_1\) before squaring and the two
models return four and zero. One signed probe reveals which is which
(Section~\ref{sec:geometry}).

\paragraph{Can a fingerprint supply the weights?}
Classical universal approximation~\cite{cybenko,hornik} gives weights
for each function. Can one continuous rule write them before the next
input arrives? With a little room for error, an answer that works at
one reading works nearby. Finitely many suffice. Where they overlap,
blend the predictions. Can the weights follow the blend?

The Meta Universal Approximation Theorem makes this an exact test.
A family can follow every finite blend continuously to arbitrary
accuracy if and only if it can approach the accuracy the fingerprint
permits on every compact problem (Section~\ref{sec:mixtures}).

\clearpage
\section{Three errors for one task}\label{sec:errors}

A subject \(\theta\) specifies an architecture and weights. Let
\(\Theta\) be a nonempty compact metric space of subjects, for instance
a finite disjoint union of compact weight sets. A finite panel \(P\)
of continuous probes \(s:\Theta\to\R\) gives the fingerprint
\(S_P(\theta)=(s(\theta))_{s\in P}\). With output probes this is
Sontag's response vector~\cite{sontag1996distinguishing}. Harb et
al.~\cite{harb2020pen} learned which states to put to a policy and used
its answers to predict its value. Herrmann et al.~\cite{herrmann2024probing}
learned representations of recurrent networks by probing them and
training an emulator. A fingerprint makes sense for one model in
isolation. The panel specifies the coordinates. A task
specifies which distinctions in those coordinates matter.

For the full set of probes in Figure~\ref{fig:lift} write \(yA=\mathcal C(-,A)\). Since every
probe \(g:P\to A\) factors as \(\mathrm{id}_A\circ g\), a compatible
assignment with value \(a\in F(A)\) at the identity must answer
\(F(g)(a)\). Thus \(\mathrm{Nat}(yA,F)\cong F(A)\), naturally in \(A\)
and the presheaf \(F\). For \(F=yV\) this recovers \(f:X\to V\) from
\(g\mapsto f\circ g\). A finite panel \(i:P\hookrightarrow X\) keeps
\(f\circ i\). Lu et al.~\cite{lu2026indra} use enriched Yoneda to
represent data samples through their relations. Here the object of
interpretation is the model itself.

Identifying subjects with equal fingerprints gives a
\emph{behavioral weight space} homeomorphic to \(S_P(\Theta)\) by
compactness. A property is readable exactly when constant on each class.
A continuous one then descends continuously. Weight-space networks
can handle neuron permutations by equivariance~\cite{navon2023dwsnet,zhou2023nfn}.
Output probes identify all implementations of the same function.
An internal probe can distinguish them.

A task \(j\) specifies a subject, a request \(q\) and possibly noise.
Without noise the route is
\[
  \underbrace{(S_P(\theta),q)}_{Oj}
     \ \xrightarrow{\ \text{hypernetwork }H\ }\ w\
     \xrightarrow{\ \text{output model }R\ }\ R(w)\ \approx\ T_j .
\]
Let \(J\) be a nonempty compact metric space of tasks, \(Z\) a metric
space and \(\BB\) a real normed space of behaviors. The observation
\(O:J\to Z\) and target \(T:J\to\BB\) are continuous. Write \(Y=O(J)\)
for the attainable readings. The continuous output model
\(R:W\to\BB\) receives only weights in a nonempty topological space \(W\).
For \(A:Y\to\BB\) put \(\Loss(A)=\sup_{j\in J}\|A(Oj)-T_j\|\).
Keep the task fixed and vary the kind of answer.
\begin{equation}\label{eq:three}
 \boxed{\quad
 \underbrace{\inf_{A:Y\to\BB}\Loss(A)}_{\Eo}
 \ \le\
 \underbrace{\inf_{H:Y\to W}\Loss(R\circ H)}_{\Er}
 \ \le\
 \underbrace{\inf_{H\in C(Y,W)}\Loss(R\circ H)}_{\Es}
 \quad}
\end{equation}
\emph{Observation.} How well can one prediction fit all tasks with the same reading?

\emph{Representation.} Can the output model realize such a prediction?

\emph{Selection.} Can one continuous rule choose the weights across readings?

These are total errors. Representation adds \(\Er-\Eo\) to the
observation error and continuity adds \(\Es-\Er\) to that. Every
continuous hypernetwork~\cite{ha2017hypernetworks} competes in the
last infimum, which can be unattained. If one reading determines
another continuously, the first can do at least as well in all three
problems by composition.

\paragraph{The half-turn.}
On page one let \(h_u(x)=u\Tp x\), \(d=(e_1+e_2)/\sqrt2\) and
\(s_u=(\alpha,\beta)=(f_u(e_1),f_u(d))\). Then
\[
 P=uu\Tp=\begin{pmatrix}\alpha&\beta-1/2\\ \beta-1/2&1-\alpha\end{pmatrix},
 \qquad h_u(x)h_u(x')=x\Tp Px' .
\]
The identity \((uu\Tp-vv\Tp)^2=\|s_u-s_v\|_2^2 I\) gives
\(\|f_u-f_v\|_\infty=\|s_u-s_v\|_2\). Turn \(u\) through half a circle.
A continuous weight \(w(P)\) for \((w\Tp x)^2\) returns to its start while \(u\) reverses.
Thus \(w(P)\Tp u\) vanishes somewhere. At \(x=u\) the target is one
and its approximation zero. The zero rule attains error one.
The two rows of \(P\) are exact since \(P\Tp P=P\).
Two signed readings \(h_1=h_u(e_1),h_2=h_u(d)\) instead give
\(u=(h_1,\sqrt2 h_2-h_1)\).
\input{halfturn-figure}

\paragraph{A second probe or a second square?}
Keep just \(\alpha\). The two diagonal lines give \(1/2\) and are
orthogonal. Their targets differ by one at \(x=d\), so prediction costs
at least \(1/2\). The constant \(1/2\) works, even with two squares
using \(I/\sqrt2\). For one square of weight \(w\),
\(\|P-ww\Tp\|_{\op}\ge\operatorname{dist}(u,\operatorname{span}w)\)
by applying the difference to \(u\). One diagonal is at distance at
least \(1/\sqrt2\). Choosing \(w=e_1\) for \(\alpha\ge1/2\) and
\(e_2\) otherwise gives error \(\sqrt{\min(\alpha,1-\alpha)}\).
Continuity still costs one by the half-turn.

\begin{center}
\small
\begin{tabular}{@{}lcc@{}}
\toprule
\((\Eo,\Er,\Es)\) & One square & Two squares\\
\midrule
\(0^\circ\) only & \((1/2,1/\sqrt2,1)\) & \((1/2,1/2,1/2)\)\\
\(0^\circ,45^\circ\) & \((0,0,1)\) & \((0,0,0)\)\\
\bottomrule
\end{tabular}
\end{center}
A second probe reveals the whole function and leaves the continuous
error at one. A second square reveals nothing new and halves it.
Add both and the error vanishes.

\paragraph{Substitution.}
For a nonempty family \(\RR\) of continuous models \(R:W_R\to\BB\), write
\(e_i(O,T;\RR)\) for the infimum over \(\RR\) of error \(i\) in
\eqref{eq:three}, abbreviating singletons by their model and writing
\(\sel=e_{\mathrm{sel}}(O,T;\RR)\). For any continuous \(A:X\to\BB\) on
nonempty compact metric \(X\), put \(d_i(A,\RR)=e_i(\mathrm{id}_X,A;\RR)\)
(\(i=\mathrm{rep},\mathrm{sel}\)) and \(d=d_{\mathrm{sel}}\). For any
nonexpanding \(g:T(J)\cup A(X)\to\BB\), composing weight rules
\(H:Y\to X\) and \(h:X\to W_R\) (continuous for selection) at \(x=H(Oj)\)
gives \(\|R(h(x))-g(T_j)\|\le\|R(h(x))-g(A(x))\|+\|A(x)-T_j\|\), hence
\begin{equation}\label{eq:substitute}
 e_i(O,g\circ T;\RR)\le
 \underbrace{e_i(O,T;A)}_{\text{reconstruction}}+
 \underbrace{d_i(g\circ A,\RR)}_{\text{translation}} .
\end{equation}

\input{probing}
\input{storage_indexing}
\input{geometry}
\input{mixtures}
\input{editing}
\input{exchange}
\input{testing_design}

\par\medskip
{\small\noindent\emph{Use of AI.} The author used generative AI to review the
literature, develop and check mathematical arguments, write verification
code, and draft and revise the manuscript. The author takes full
responsibility for its contents.\par}
\clearpage
\appendix
\input{weights}
\printbibliography
\end{document}

%% file: 01_figure.tex
\begin{figure}[H]
\centering
\ifdefined\pdfxform
\newcommand{\networkglyph}[5]{%
  \foreach \hiddenunit in {1,...,#2} {
    \foreach \inputunit in {1,...,#1} {
      \draw[edge] (-#4,{(\inputunit-(#1+1)/2)*#5}) -- (0,{(\hiddenunit-(#2+1)/2)*#5});
    }
    \foreach \outputunit in {1,...,#3} {
      \draw[edge] (0,{(\hiddenunit-(#2+1)/2)*#5}) -- (#4,{(\outputunit-(#3+1)/2)*#5});
    }
  }
  \foreach \layer/\layerwidth in {-1/#1,0/#2,1/#3} {
    \foreach \i in {1,...,\layerwidth} {
      \filldraw[neuron] ({\layer*#4},{(\i-(\layerwidth+1)/2)*#5}) circle[radius=1.08pt];
    }
  }
}
\begin{adjustbox}{max width=\linewidth}
\begin{tikzpicture}[x=.0221cm,y=-.0176cm,>=stealth,
  every node/.style={inner sep=0pt,outer sep=0pt},
  card/.style={draw=black,line width=.6pt},
  column/.style={font=\small\bfseries}, title/.style={font=\footnotesize\bfseries,anchor=west},
  note/.style={font=\scriptsize,align=center}, labeltext/.style={font=\fontsize{7.4}{8.6}\selectfont},
  explanation/.style={font=\fontsize{7.2}{8.8}\selectfont,align=center},
  slot/.style={font=\fontsize{7.2}{8}\selectfont},
  exact/.style={draw=black,fill=white,semithick},
  net/.style={draw=black,fill=white,semithick},
  edge/.style={draw=black,line width=.32pt},
  neuron/.style={draw=black,fill=white,line width=.4pt},
  view/.style={draw=black,fill=white,semithick},
  arrow/.style={->,semithick,shorten <=1pt,shorten >=1pt},
  probe/.style={arrow,draw=black}]
\node[column] at (156,12) {1. Functions};
\node[note] at (156,30) {Turn inputs into outputs};
\node[column,text=black] at (504,12) {2. Probes};
\node[note] at (504,30) {Compare the direct route with the route through probes};
\node[rotate=90,note] at (16,132) {\textcolor{black}{\textbf{Category theory}}\\Exact correspondence};
\node[rotate=90,note] at (16,338) {\textcolor{black}{\textbf{Neural networks}}\\Approximation};

\draw[card] (46,46) rectangle (266,218);
\draw[card] (286,46) rectangle (722,218);
\draw[card] (46,246) rectangle (266,430);
\draw[card,line width=1.1pt,fill=white] (286,246) rectangle (722,430);
\foreach \x/\name in {156/Approximate \(f\),504/Finite-probe analogue} {
  \draw[arrow,black] (\x,219) -- (\x,244);
  \node[labeltext,anchor=west,text=black] at ({\x+8},232) {\name};
}
\node[title,font=\fontsize{8}{9}\selectfont\bfseries] at (57,64) {Function (morphism in \(\mathbf{Set}\))};
\node[title] at (298,64) {Yoneda lemma (1954)};
\node[labeltext,anchor=east,text=black] at (712,64)
  {\(F:\mathcal C^{\mathrm{op}}\to\mathbf{Set}\)};
\node[title] at (58,263) {Classical UAT (1989)};
\node[title,text=black] at (298,261) {Meta UAT};
\node[labeltext,anchor=east,text=black] at (712,258.5) {Two-probe edit \(\ T_q(f_{u,v})=f_{q,v}\)};

\foreach \y/\domain/\codomain/\ink in {126/X/Y/black,332/I^d/\mathbb R/black} {
  \node[circle,draw=black,fill=white,minimum size=6mm] (source) at (82,\y) {\(\domain\)};
  \node[circle,draw=black,fill=white,minimum size=6mm] (target) at (230,\y) {\(\codomain\)};
  \draw[arrow,\ink] (source) -- (target);
}
\draw[exact] (131,106) rectangle (181,146);
\node at (156,126) {\(f\)};
\foreach \x/\name in {82/inputs,156/rule,230/outputs}
  \node[slot] at (\x,157) {\name};
\node[explanation] at (156,192) {Each \(x\) has one image \(f(x)\).};

\draw[net] (131,312) rectangle (181,352);
\begin{scope}[shift={(156,332)}]\networkglyph{2}{3}{1}{14}{12}\end{scope}
\foreach \x/\name in {82/inputs,156/neural net \(R(\theta)\),230/output}
  \node[slot] at (\x,366) {\name};
\node[explanation] at (156,400) {Choose \(\theta\) to approximate \(f\).};

\foreach \offset in {0,200} {
  \begin{scope}[shift={(0,\offset)}]
    \draw[view] (356,155) rectangle (412,183);
  \end{scope}
}
\draw[exact] (362,85) rectangle (406,121);
\node at (384,103) {\(A\)};
\draw[exact] (584,85) rectangle (660,121);
\node at (622,103) {\(F(A)\)};
\node at (384,169) {\(yA\)};
\draw[exact] (580,152) rectangle (664,186);
\node[font=\footnotesize] at (622,169) {\(\mathrm{Nat}(yA,F)\)};

\node[slot,text=black] at (326,82) {all probes};
\foreach \dy in {-11,0,11} \draw[probe] (304,{103+\dy}) -- (361,{103+\dy/2});
\node[labeltext] at (326,125) {\(g:P\to A\)};
\draw[arrow,dashed,black] (406,103) -- node[above=2pt,slot]{\(A\mapsto F(A)\)} (584,103);
\draw[|->,semithick,black] (384,124) -- node[right=3pt,slot]{probe views} (384,152);
\draw[|->,semithick] (415,169) -- node[above=2pt,slot]{natural assignments} (578,169);
\draw[arrow,black] (622,152) -- node[left=2pt]{\(\sim\)} node[right=2pt,labeltext,text=black]{1-to-1 match} (622,121);
\node[explanation] at (504,202)
  {Evaluation at the identity gives \(\mathrm{Nat}(yA,F)\cong F(A)\).};

\begin{scope}[shift={(0,200)}]
  \draw[net,dashed] (360,84) rectangle (408,122);
  \draw[net] (598,84) rectangle (646,122);
  \foreach \x/\name in {384/net \(f\),622/target \(T_q(f)\)} {
    \begin{scope}[shift={(\x,103)}]\networkglyph{2}{3}{1}{14}{11}\end{scope}
    \node[slot,text=black] at (\x,74.5) {\name};
  }
  \node at (384,169) {\(S(f)\)};
  \draw[net,thick] (589,149) rectangle (655,189);
  \begin{scope}[shift={(622,169)}]\networkglyph{3}{4}{3}{18}{9}\end{scope}
  \node[slot,text=black] at (622,199) {hypernetwork \(H\)};

  \node[slot,text=black] at (326,82) {two probes};
  \foreach \dy in {-9,9} \draw[probe] (304,{103+\dy}) -- (359,{103+\dy/2});
  \node[labeltext] at (326,125) {\(p_1,p_2\)};
  \draw[arrow,dashed,black] (408,103) -- node[above=2pt,slot]{requested edit \(T_q\)} (598,103);
  \draw[probe] (384,122) -- node[right=3pt,slot]{outputs} (384,155);
  \draw[arrow,black] (412,169) -- node[above=2pt,slot]{fingerprint \((u,v)\)} (589,169);
  \draw[arrow,black] (691,169) -- node[pos=.12,above=1pt,slot]{request \(q\)} (655,169);
  \draw[arrow,black] (622,149) -- node[left=2pt]{\(\approx\)} node[right=2pt,font=\fontsize{7}{8}\selectfont,text=black]{\(w\mapsto R(w)\)} (622,122);
\end{scope}
\node[explanation] at (504,417)
  {One continuous rule writes the weights for every \(u,v,q\).};
\end{tikzpicture}
\end{adjustbox}
\else
\includegraphics[width=\linewidth]{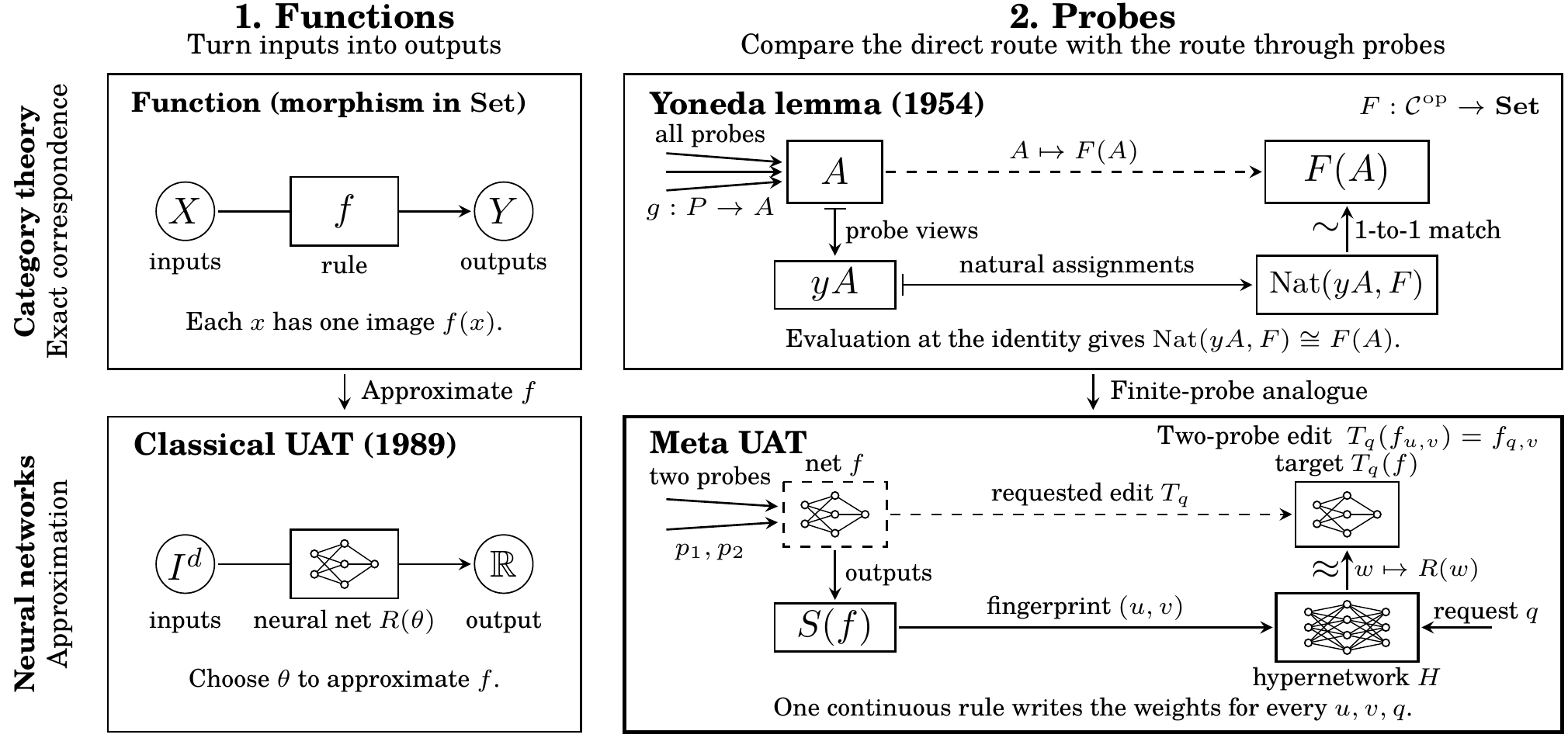}
\fi
\caption{Let \(I=[0,1]\). At left, one hidden layer of variable width
with biases, continuous sigmoidal activation and linear readout suffices
to approximate any continuous \(f:I^d\to\R\). The upper right is schematic.
At lower right, for each family in \editexamples{} and each \(\varepsilon>0\), one hypernetwork
returns \(w=H((u,v),q)\) with \(\|R(w)-f_{q,v}\|_\infty<\varepsilon\)
for all exact readings \(u,v\in I\) and requests \(q\in I\).}\label{fig:lift}
\end{figure}

%% file: halfturn-figure.tex
\begin{figure}[H]
\centering
\ifdefined\pdfxform
\begin{adjustbox}{max width=\linewidth}
\begin{tikzpicture}[x=1cm,y=1cm,>=stealth,line join=round,font=\small]
  \foreach \x/\head/\sub in {
    0.0/{Subject \(f_u\)}/{1 squared neuron},
    3.55/{Probes \(S_P\)}/{\(0^\circ, 45^\circ\) readings},
    7.10/{Hypernetwork \(H\)}/{continuous rule},
    10.65/{Output \(R(w)\)}/{1 vs.\ 2 squares}
  } {
    \draw[line width=.65pt,rounded corners=2pt,fill=white] (\x,2.15) rectangle ++(2.85,0.92);
    \node[font=\footnotesize\bfseries] at (\x+1.425,2.78) {\head};
    \node[font=\scriptsize] at (\x+1.425,2.40) {\sub};
  }
  \foreach \ax in {2.88,6.43,9.98} {
    \draw[->,semithick] (\ax,2.61) -- ++(0.64,0);
  }

  \begin{scope}[shift={(1.95,-0.15)}]
    \def\rzero{0.58}
    \def\rmax{1.42}
    \draw[black!22,thin] (0,0) circle (\rmax);
    \draw[dashed,semithick] (0,0) circle (\rzero);
    \foreach \ang/\lbl in {0/{0^\circ},45/{45^\circ},90/{90^\circ},180/{180^\circ}} {
      \draw[black!22,thin] (\ang:\rzero) -- (\ang:\rmax);
      \node[font=\scriptsize,black!75] at (\ang:1.63) {\(\lbl\)};
    }
    \draw[very thick,fill=black!6,smooth,domain=0:360,samples=120]
      plot (\x:{\rzero + (\rmax-\rzero)*cos(\x-25)*cos(\x-25)}) -- cycle;
    \draw[->,thick] (0,0) -- (25:0.50);
    \node[font=\scriptsize\bfseries] at (25:0.32) [above left=1pt] {\(u\)};
    \draw[very thick] (0:\rzero) -- (0:{\rzero+(\rmax-\rzero)*0.821});
    \fill (0:{\rzero+(\rmax-\rzero)*0.821}) circle (2.2pt);
    \draw[very thick] (45:\rzero) -- (45:{\rzero+(\rmax-\rzero)*0.883});
    \fill (45:{\rzero+(\rmax-\rzero)*0.883}) circle (2.2pt);
    \node[font=\footnotesize\bfseries] at (0,-1.88) {(a) Two-probe fingerprint \(f_u\)};
    \node[font=\scriptsize,black!75] at (0,-2.16) {\(0^\circ, 45^\circ\) determine all angles};
  \end{scope}

  \begin{scope}[shift={(6.75,-0.15)}]
    \def\rzero{0.58}
    \def\rmax{1.42}
    \draw[black!22,thin] (0,0) circle (\rmax);
    \path[fill=black!10,even odd rule]
      plot[domain=0:360,samples=120] (\x:{\rzero + (\rmax-\rzero)*cos(\x-25)*cos(\x-25)}) -- cycle
      (0,0) circle (\rzero);
    \path[pattern=north east lines,pattern color=black!40,even odd rule]
      plot[domain=0:360,samples=120] (\x:{\rzero + (\rmax-\rzero)*cos(\x-25)*cos(\x-25)}) -- cycle
      (0,0) circle (\rzero);
    \draw[very thick,domain=0:360,samples=120]
      plot (\x:{\rzero + (\rmax-\rzero)*cos(\x-25)*cos(\x-25)}) -- cycle;
    \draw[very thick,dashed] (0,0) circle (\rzero);
    \node[font=\scriptsize\bfseries,fill=white,inner sep=1.5pt] at (0,0) {\(Pw=0\)};
    \draw[<->,thick] (205:\rzero) -- (205:\rmax);
    \node[font=\scriptsize\bfseries,fill=white,inner sep=1pt] at (224:1.66) {err \(=1\)};
    \node[font=\footnotesize\bfseries] at (0,-1.88) {(b) 1 output square: \(\Es=1\)};
    \node[font=\scriptsize,black!75] at (0,-2.16) {hatched area = disagreement};
  \end{scope}

  \begin{scope}[shift={(11.55,-0.15)}]
    \def\rzero{0.58}
    \def\rmax{1.42}
    \draw[black!22,thin] (0,0) circle (\rmax);
    \draw[dashed,thin,black!55] (0,0) circle (\rzero);
    \draw[line width=2.2pt,black!35,domain=0:360,samples=120]
      plot (\x:{\rzero + (\rmax-\rzero)*cos(\x-25)*cos(\x-25)}) -- cycle;
    \draw[thick,dashed,domain=0:360,samples=120]
      plot (\x:{\rzero + (\rmax-\rzero)*cos(\x-25)*cos(\x-25)}) -- cycle;
    \node[font=\scriptsize\bfseries] at (0,0) {\(P\Tp P=P\)};
    \node[font=\footnotesize\bfseries] at (0,-1.88) {(c) 2 output squares: \(\Es=0\)};
    \node[font=\scriptsize,black!75] at (0,-2.16) {exact match at every angle};
  \end{scope}
\end{tikzpicture}
\end{adjustbox}
\else
\includegraphics[width=\linewidth]{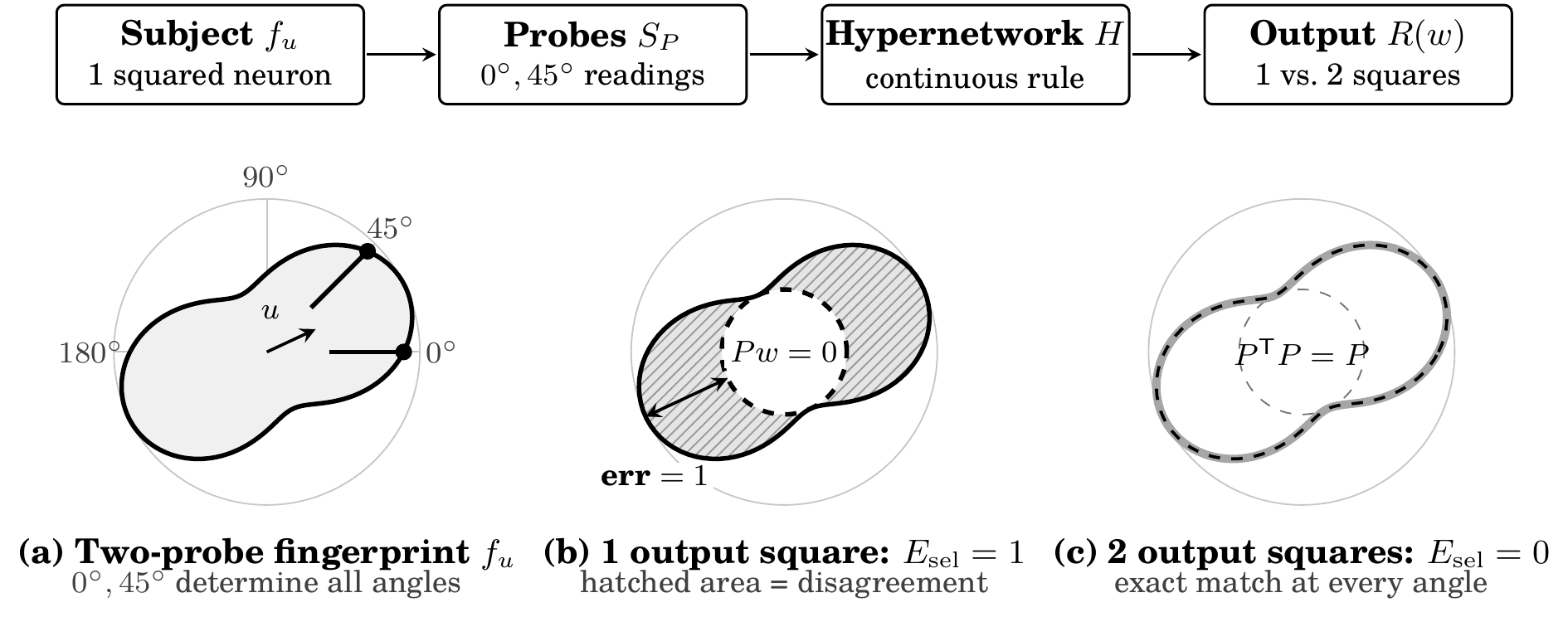}
\fi
\caption{Radius above the inner circle records the output in that
direction. (a) Two readings determine the curve. (b) After half a
turn the readings return and \(u\) reverses. Somewhere \(w\Tp u=0\),
even if \(w\ne0\). The plot shows \(Pw\), which vanishes there.
Projection cannot increase error since
\(\|P(ww\Tp-P)P\|_{\op}\le\|ww\Tp-P\|_{\op}\).
(c) Two squares follow the entire curve.}
\label{fig:halfturn}
\end{figure}

%% file: probing.tex
\section{Effective probing under noise}\label{sec:recovery}\label{sec:pairs}
He et al.~\cite{he2019sensitive} select inputs sensitive to changes
in a network. Leshin et al.~\cite{leshin2026endpoints} compare output
distributions on fixed prompts to monitor endpoint stability.
Kahana et al.'s ProbeGen~\cite{probegen} learns probes for predicting
model properties. Once the changes of interest are fixed, which pairs must a panel separate?
At a given reading, each scalar target permits an interval of answers.
If every two intervals meet, a common answer exists. This works at every
input and in every output coordinate. For weights, even three lines will
defeat a pairwise test (Section~\ref{sec:orient}).

Take a nonempty compact metric input space \(K\), \(d\ge1\), and
\[
 \BB=C(K,\R^d),\qquad \|f\|_\infty=\max_{x\in K,\,1\le i\le d}|f_i(x)|.
\]
Write \(\Delta_{jk}=\|T_j-T_k\|_\infty\) and \(s_{jk}=d_Z(Oj,Ok)\).
The sensitivity bound \(L\) applies to the behavior predicted by \(A\).
For \(A=R\circ H\), the bound \(\Lip(A)\le\Lip(R)\Lip(H)\) holds when both
factors are Lipschitz. A bound on the weights alone does not give \(L\).

\begin{prop}[Recovery from pairs]\label{prop:recovery}
Under Section~\ref{sec:errors}, prescribe continuous tolerances
\(a_j\ge0\) on \(J\) and a continuous pseudometric \(\rho\) on \(Y\).
A predictor can meet every tolerance and satisfy
\(\|A(y)-A(z)\|_\infty\le\rho(y,z)\) exactly when
\[
             \boxed{\Delta_{jk}\le a_j+a_k+\rho(Oj,Ok)\quad(j,k\in J).}
\]
Without a prescribed \(\rho\), checking just equal readings suffices
even for continuous prediction. In particular, the optimum at slope
\(L\ge0\) and the unrestricted optimum are
\begin{align}
 E_L&=\tfrac12\max_{j,k\in J}\{\Delta_{jk}-Ls_{jk}\},\label{eq:L}\\
 \Eo&=\tfrac12\max_{Oj=Ok}\Delta_{jk}.\label{eq:fiber}
\end{align}
Both are attained. In \eqref{eq:fiber} one can even choose \(A\)
continuous on \(Y\).
\end{prop}
\begin{proof}
The triangle inequality through the two predictions gives the test.
At equal readings the predictions coincide for any rule. Conversely
take the McShane--Whitney envelope~\cite{mcshane,whitney}
\[
  A(y)_i(x)=\max_{j\in J}\{T_j(x)_i-a_j-\rho(y,Oj)\}.
\]
Compactness gives continuity in \(x\). Each term varies by at most
\(\rho(y,z)\) from \(y\) to \(z\), so the maximum does too. At \(y=Ok\)
the term \(j=k\) gives \(T_k(x)_i-a_k\), and the pair test bounds every
term above by \(T_k(x)_i+a_k\).

If only equal readings have been checked, put
\(g_{jk}=(\Delta_{jk}-a_j-a_k)_+\) and take
\[
 \rho(y,z)=\sup_{s_{jk}>0} g_{jk}\min\{1,d_Z(y,z)/s_{jk}\}
 \qquad(\sup\emptyset=0).
\]
This bounded supremum of truncated metrics is a pseudometric supplying
each pair's required gap. Pairs with \(g_{jk}\ge\delta>0\) form a
compact set disjoint from \(s_{jk}=0\), so their terms vanish uniformly
as \(d_Z(y,z)\to0\) while the rest are at most \(\delta\), giving
continuity. Taking \(\rho=Ld_Z\) or testing equal readings at constant
tolerance yields \eqref{eq:L}--\eqref{eq:fiber}, providing an explicit
alternative to continuous insertion~\cite{insertion}.
\end{proof}

Formula~\eqref{eq:fiber} gives the radius of information~\cite[Sec.~2]{traub}
when coordinate intervals suffice. The norm matters: three
indistinguishable vertices of a unit equilateral triangle permit scalar
query error \(1/2\), whereas committing to one vector beforehand costs
the circumradius \(1/\sqrt3\).

\paragraph{What does it cost to match the best prediction on one task?}
Several predictions can be equally good. A model need only match one.
Put \(e=\Eo\) and let \(\mathcal A\) be the nonempty set of continuous
predictions of loss \(e\).

\begin{lemma}[The cost on one task]\label{lem:task}
In the coordinate maximum norm above, for every continuous prediction
\(B:Y\to\BB\) and every prescribed output model \(R\),
\[
 \Loss(B)=e+\min_{A\in\mathcal A}\|B-A\|_\infty,\qquad
 \Es(R)=e+\inf_{A\in\mathcal A}d(A,\{R\}).
\]
Here \(d(A,\{R\})\) is the best uniform error in constructing
\(A\) by a continuous choice of weights for \(R\).
\end{lemma}
\begin{proof}
For feasible budgets \(a_j\) as in Proposition~\ref{prop:recovery}
(with or without \(\rho\)), predictors \(\mathcal F\) meeting them,
and continuous \(B\) respecting any prescribed \(\rho\), put
\(\delta=\max_j(\|B(Oj)-T_j\|_\infty-a_j)_+\). The triangle inequality
gives \(\min_{A\in\mathcal F}\|B-A\|_\infty\ge\delta\). For equality add
one task per reading \(y\) asking for \(B(y)\) within \(\delta\).
On \(J\sqcup Y\) old pairs pass by feasibility and new pairs by the
bound on \(B\). Mixed pairs pass since
\(\|B(y)-T_j\|_\infty\le\rho(y,Oj)+\delta+a_j\).
Without \(\rho\) test only \(y=Oj\) in the mixed case.
Proposition~\ref{prop:recovery} gives the required \(A\).
Set \(a_j=e\) without \(\rho\) for the first identity,
then take the infimum over continuous \(H\) with
\(B=R\circ H\)~\cites[compare][Cor.~2.3]{yost1979}[Thm.~3.1]{dutta2011}.
\end{proof}

Allowing every optimal prediction is essential: if scalar targets are
\(-1,1\) at one reading and \(1\) at a second, zero is already optimal
with \(e=1\) while missing the second midpoint by one. With Euclidean
loss the identity fails on \(\pm(1,0)\), where \((0,1)\) is distance one
from the unique optimum \((0,0)\) yet has loss \(\sqrt2\).

\paragraph{Choosing probes under uncertainty.}
Fix a request. Row \(i\) asks for \(t_i\) within \(a_i\ge0\) and gives
a reading anywhere in the closed maximum-norm box of radius \(\eta\ge0\)
about \(z_i\). Put \(\Delta_{ij}=\|t_i-t_j\|_\infty\) and
\(g_{ij}=(\|z_i-z_j\|_\infty-2\eta)_+\), the closest distance between
boxes. On the disjoint union of boxes Proposition~\ref{prop:recovery} gives
\begin{equation}\label{eq:check}
   \text{meet all budgets at slope at most }L
   \quad\Longleftrightarrow\quad
   \Delta_{ij}\le a_i+a_j+L g_{ij}\quad\text{for every pair}.
\end{equation}
Without a slope limit check just the overlapping pairs. If those
pass, the least slope is the largest
\((\Delta_{ij}-a_i-a_j)_+/g_{ij}\) over positive gaps, or zero if
there are none.

Suppose the same answer faces edit checks \(E\) and preservation checks
\(C\) on the same output coordinates. The check label is hidden.
First test preservation pairs at their ceilings \(a_p\). If these pass,
the edit pairs and mixed pairs give the least common edit error
\[
 \max\left\{\max_{i,j\in E}\frac{\Delta_{ij}-Lg_{ij}}2,\quad
             \max_{i\in E,\,p\in C}(\Delta_{ip}-Lg_{ip}-a_p)\right\}.
\]

\paragraph{Which probes matter and which are redundant?}
Take targets \(0,1\) with budget \(0.1\) each, requiring reading gap
\(0.10\) at slope eight. A first probe gives \(0.01\); a second offers
\(0.11\). Under noise \(0.005\) at each end, \(0.10\) survives:
\begin{center}
\small
\begin{tabular}{@{}lccccc@{}}
\toprule
Panel & Noise & Closest gap & \(\Eo\) & \(E_8\) & Least \(L\)\\
\midrule
First probe & 0 & 0.01 & 0 & 0.46 & 80\\
First probe & 0.005 & 0 & 0.5 & 0.5 & impossible\\
Both probes & 0.005 & 0.10 & 0 & 0.10 & 8\\
\bottomrule
\end{tabular}
\end{center}
At the same gap, holding one target within \(0.02\) leaves at least
\(1-8(0.10)-0.02=0.18\) error on the other. This bound is attained.
\input{probing-figure}
For \(L>0\), each pair with \(\Delta_{ij}>a_i+a_j\) requires a probe
separating nominal readings by at least
\(2\eta+(\Delta_{ij}-a_i-a_j)/L\). Selecting a least-cost panel from a
finite catalog is therefore set cover, and a probe is redundant in a
feasible panel precisely when every pair it covers remains covered.
One violating pair refutes a uniform guarantee. A passing panel
certifies free prediction on the specified tasks. The mixture test in
Theorem~\ref{thm:muat} transfers \eqref{eq:fiber} to the infimum for
continuous weights. Tight ceilings require attainment. Transferring
\eqref{eq:L} also requires control of the realized output slope.

For jointly real analytic \(r\)-parameter families on connected domains,
Sontag~\cite[Thm.~1]{sontag1996distinguishing} shows that \(2r+1\)
generic inputs separate all distinct functions. Sarangi et
al.~\cite[Thm.~9]{sarangi} show how access to layer activations can
even identify weights with \(1+\max_{i<L}d_i\) inputs for their fully
connected networks with analytic, injective, nonpolynomial activation.
This holds for almost every such panel outside a panel-dependent
exceptional set of weights.
What if only some distinctions matter? Let \(q:J\to Q\) be a continuous
request into a metric space. Write \(j\sim k\) when \(q(j)=q(k)\)
and all available continuous real probes agree.

\begin{corollary}[The information left after all finite panels]\label{cor:panels}
For an output family satisfying the finite mixture criterion of Theorem~\ref{thm:muat}\textup{(i)},
\[
  \inf_{P\ {\rm finite}}\sel(O_P,T)
              =\tfrac12\max_{j\sim k}\|T_j-T_k\|_\infty,
       \qquad O_Pj=((s(j))_{s\in P},q(j)).
\]
Arbitrarily accurate synthesis is possible if and only if, at equal
requests, agreement on all probes implies agreement on the target.
\end{corollary}
\begin{proof}
Equivalent tasks share every prediction, giving the lower bound.
Conversely, for \(e\) above the right side, equal-request pairs with
\(\|T_j-T_k\|_\infty\ge2e\) form a compact set; each is separated on a
neighborhood by some probe, a finite subcover gives \(P\), and
\eqref{eq:fiber} with Theorem~\ref{thm:muat} completes the proof.
\end{proof}

%% file: probing-figure.tex
\begin{figure}[H]
\centering
\ifdefined\pdfxform
\begin{adjustbox}{max width=\linewidth}
\begin{tikzpicture}[x=1cm,y=1cm,>=stealth,line join=round,font=\small]
  \begin{scope}[shift={(0,0)}]
    \def\rzero{0.62}
    \def\rmax{1.56}
    \draw[black!22,thin] (0,0) circle (\rmax);
    \draw[dashed,thin,black!55] (0,0) circle (\rzero);
    \foreach \ang/\lbl in {0/{0^\circ},90/{90^\circ},180/{180^\circ}} {
      \draw[black!20,thin] (\ang:\rzero) -- (\ang:\rmax);
      \node[font=\scriptsize,black!75] at (\ang:1.78) {\(\lbl\)};
    }
    \draw[black!20,thin] (45:\rzero) -- (45:\rmax);
    \draw[very thick,domain=0:360,samples=120]
      plot (\x:{\rzero + (\rmax-\rzero)*cos(\x-45)*cos(\x-45)}) -- cycle;
    \draw[thick,dashed,domain=0:360,samples=120]
      plot (\x:{\rzero + (\rmax-\rzero)*cos(\x+45)*cos(\x+45)}) -- cycle;
    \fill (0:{\rzero + 0.5*(\rmax-\rzero)}) circle (2.2pt);
    \node[font=\scriptsize,fill=white,inner sep=1pt,anchor=west] at (1.16,-0.28) {\(0^\circ\): tied (\(0.50\))};
    \draw[densely dotted,thick] (90:\rzero) -- (90:{\rzero + 0.5*(\rmax-\rzero)});
    \filldraw[fill=white,thick] (90:{\rzero + 0.5*(\rmax-\rzero)}) circle (2.2pt);
    \node[font=\scriptsize,fill=white,inner sep=1pt,anchor=east] at (-0.18,1.30) {\(90^\circ\): gap \(0\)};
    \draw[<->,very thick] (45:\rzero) -- (45:\rmax);
    \fill (45:\rmax) circle (2.3pt);
    \fill (45:\rzero) circle (2.0pt);
    \node[font=\scriptsize\bfseries,fill=white,inner sep=1.2pt,anchor=west] at (1.18,1.22) {\(45^\circ\): gap \(1\)};
    \node[font=\footnotesize\bfseries] at (0,-2.05) {(a) Choosing the second probe angle};
    \node[font=\scriptsize,black!75] at (0,-2.34) {solid: \(+45^\circ\); dashed: \(-45^\circ\) twin};
  \end{scope}

  \begin{scope}[shift={(6.5,0)}]
    \def\gap{abs(mod(\x+45,90)-45)*pi/180}
    \path[fill=black!18,even odd rule]
      plot[domain=0:360,samples=361] (\x:{.62+.94*min(1,.58+\gap)}) -- cycle
      plot[domain=0:360,samples=361] (\x:{.62+.94*max(0,.42-\gap)}) -- cycle;
    \draw[black!40,thin] (0,0) circle (1.56) (0,0) circle (.62);
    \draw[very thick,domain=0:360,samples=181]
      plot (\x:{.62+.94*cos(\x-45)^2}) -- cycle;
    \draw[thick,dashed,domain=0:360,samples=181]
      plot (\x:{.62+.94*cos(\x+45)^2}) -- cycle;
    \foreach \ang in {0,90,180,270}
      \draw[very thick,|-|] (\ang:1.0148) -- (\ang:1.1652);
    \node[font=\footnotesize\bfseries] at (0,-2.05) {(b) What the axes leave open};
    \node[font=\scriptsize,black!75] at (0,-2.34) {axis readings \(1/2\pm0.08\)};
  \end{scope}
\end{tikzpicture}
\end{adjustbox}
\else
\includegraphics[width=\linewidth]{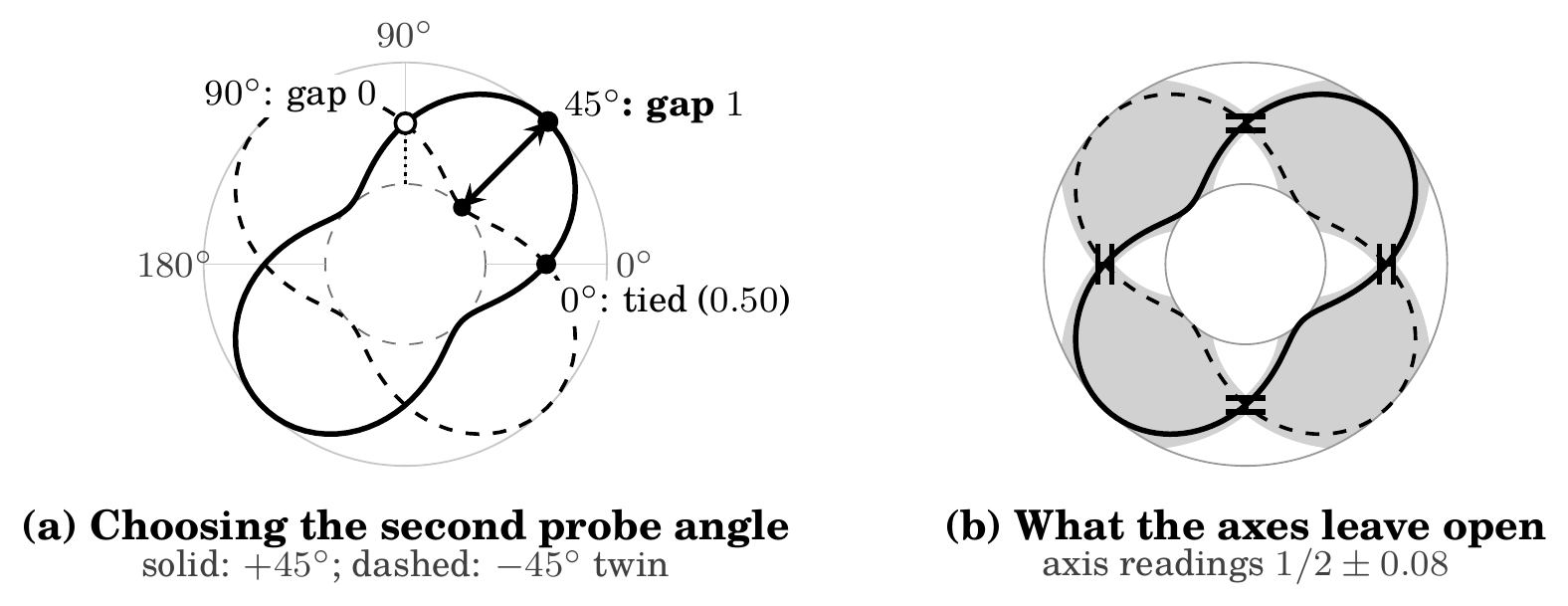}
\fi
\caption{(a) The diagonals agree on both axes. One diagonal probe
separates them maximally. (b) For even responses in \([0,1]\) varying
by at most one per radian, the axes allow \(1/2\pm(0.08+d)\), clipped
to \([0,1]\), at angular distance \(d\) from the nearest axis.
Here the envelope bounds variation with input angle. In \eqref{eq:L}
it bounds variation with the fingerprint.}
\label{fig:probing}
\end{figure}

%% file: storage_indexing.tex
\section{Storing and indexing weight space by behavior}\label{sec:storage}
\subsection{The cost of storing learned behavior}
Blackwell's comparison of experiments and its extensions ask what an
observation is worth through the decisions it supports
\cite{blackwellExperiments,torgersenDef,features2015}. Here a decision
may itself be a set of weights. Compare a rule that sees \(\theta\)
with one that sees only \(S(\theta)\). Measure the change in the full
profile \(F\) by
\(D_F(\theta,\phi)=\|F(\theta)-F(\phi)\|_\infty\).

\begin{prop}[When a fingerprint can replace the subject]\label{prop:replace}
Let \(S:\Theta\to Y\) be a continuous fingerprint onto a metric space
and \(F:\Theta\to\BB\) a continuous profile on compact metric \(\Theta\),
with \(\BB=C(K,\R^d)\). Over all output models \(R\) and requests
\(T:\Theta\to\BB\) with \(\|T(\theta)-T(\phi)\|_\infty\le D_F(\theta,\phi)\),
put \(\Delta_i(S,T;R)=e_i(S,T;R)-e_i(\mathrm{id}_\Theta,T;R)\). Then
\[
 \max_{T,R}\Delta_i(S,T;R)=e_i(S,F;F)=:C_i(S),
 \qquad i\in\{\mathrm{obs},\mathrm{rep},\mathrm{sel}\}.
\]
\end{prop}
\begin{proof}
For prediction compare gaps in \eqref{eq:fiber}. For weights, reconstruct
a subject \(\hat\theta(S\theta)\in\Theta\) and give it to the old rule.
The old rule incurs its usual error on \(\hat\theta\). Changing the
target back to \(T(\theta)\) adds at most \(D_F(\hat\theta,\theta)\).
This is \eqref{eq:substitute} with \(A=F\) and \(T=g\circ F\) for a
nonexpanding \(g\). Taking infima gives the bound. Asking for \(F\) in
the original family \(R=F\) attains it in all three cases, since the
old rule can return \(\theta\) itself.
\end{proof}

Because \(T=R=F\) maximizes the loss simultaneously for every panel,
\[
 \inf_P\max_{T,R}\Delta_i(S_P,T;R)
 =\max_{T,R}\inf_P\Delta_i(S_P,T;R)
 =\inf_P C_i(S_P).
\]
Knowing the downstream nonexpanding use beforehand can help on
individual tasks, but leaves the minimax storage guarantee unchanged.

\paragraph{Exact spectral sizing on a ball.}\label{sec:sizing}
Can one generated weight require ninety-nine probes? Let the subject
\(u\) range over the closed Euclidean unit ball \(J\subset\R^p\), take
real \(p\)-column matrices \(A,B\), a target subspace \(V\), and \(r\ge0\)
real code coordinates. The order is
\[
        u\ \xrightarrow{\ A\ }\ Au\ \xrightarrow{\ H\ }\
        w\in\R^r\ \xrightarrow{\ R\ }\
        R(w)\in V\ \approx\ Bu .
\]

\begin{theorem}[Exact sizing on a ball]\label{thm:size}
Among all continuous encoders \(H:A(J)\to\R^r\) and continuous decoders
\(R:\R^r\to V\), linear maps attain the minimum uniform Euclidean error
\begin{equation}\label{eq:size}
 \boxed{\displaystyle
 \max\left\{
 \underbrace{\|B|_{\ker A}\|_{\op}}_{\text{unobserved}},
 \quad\underbrace{\|(I-\Pi_V)B\|_{\op}}_{\text{outside the output span}},
 \quad\underbrace{\sigma_{r+1}(B)}_{\text{beyond the code dimension}}
 \right\}.}
\end{equation}
Missing singular values count as zero.
\end{theorem}
\begin{proof}
Opposite points \(u,-u\in J\cap\ker A\) share probes and force error at
least \(\|Bu\|\); distance to \(V\) forces the second term; and on the
unit sphere of the leading \(r+1\) right singular directions of \(B\),
Borsuk--Ulam~\cite{borsuk} gives \(H(Au)=H(-Au)\), forcing error at
least \(\sigma_{r+1}(B)\) even for an arbitrary readout or deferred
unit-ball linear query.

Conversely, let \(e\) be the maximum in \eqref{eq:size} and put \(P=\Pi_V\) and
\(C=(e^2 I-B\Tp(I-P)B)^{1/2}\). On \(\ker A\), \(\|PBu\|\le\|Cu\|\), so
\(Cu\mapsto PBu\) extends by zero on \(C(\ker A)^\perp\) to a linear
contraction \(G\)~\cite{parrott,dkw}. Then \(M=PB-GC\) maps into \(V\),
vanishes on \(\ker A\) (hence factors linearly through \(A\)), and obeys
\(\|Bu-Mu\|^2=\|(I-P)Bu\|^2+\|GCu\|^2\le e^2\|u\|^2\)~\cite{sou,wei}.
With the dimension limit, apply this completion once with temporary
readings along the top \(\min(r,p)\) right singular vectors to obtain
a subspace \(S\subset V\) of dimension at most \(r\) with \(\|(I-\Pi_S)B\|\le e\),
then a second time from the actual probes \(A\) into \(S\).
\end{proof}

When \(r\ge1\), the three terms \(a,b,c\) of \eqref{eq:size} give
\((\Eo,\inf_R\Er(R),\inf_R\Es(R))=(a,\max\{a,b\},\max\{a,b,c\})\).
Here \(R\) may be a continuous surjection onto \(V\) for separate
choices of weights, for instance by a space-filling curve on each of
a sequence of growing cubes joined by paths.
For tolerance \(\varepsilon\ge\|(I-\Pi_V)B\|_{\op}\), exactly
\(k=\#\{i:\sigma_i(B)>\varepsilon\}\) freely chosen linear probes and
\(k\) code coordinates suffice. Fewer code coordinates violate the third
bound. Fewer probes, even chosen adaptively, leave a unit vector in the
leading \(k\)-space orthogonal to every probe along the all-zero
transcript. On a discrete tree the answer can differ. Locating a leaf
by prefix tests takes \(h\) successive bit queries where simultaneous
queries of the bit at each internal node take \(2^h-1\)
\cite{herrmann2024probing,gerbnerpath}.

For \(Bu=(u_1+\cdots+u_{100})/10\) and \(V=\R\), reading \(m\) single
coordinates leaves error \(\sqrt{1-m/100}\). At tolerance \(0.1\) one
must measure \(99\) coordinates. One need store only their scaled sum.
If the sender sees \(u\) but \emph{any} unit linear query may come
later, the same antipodal test requires \(100\) continuous code
coordinates at this tolerance.

\paragraph{One missing coordinate on mixtures.}
For \(m\ge2\) mixture columns \(Ap\mapsto Bp\) on \(p\in\Delta_m\), put
\(\Delta_m=\{p\ge0:\sum_{i=1}^m p_i=1\}\),
\(D=\mathbf1^\perp\) and \(k=\operatorname{rank}(B|_D)\).

\begin{prop}[Disjoint mixtures]\label{prop:mixture-size}
Arbitrary accuracy with an \(r\)-coordinate continuous code requires
\(\ker(A|_D)\subseteq\ker(B|_D)\) and \(r\ge k\), which allow exact
affine reconstruction. Every uniform error \(e\), even with arbitrary
readout, obeys (empty suprema count as zero)
\begin{equation}\label{eq:inscribed}
 e\ge\max\left\{
 \sup_{\substack{z\in D\cap\ker A\\\|z\|_1=1}}\|Bz\|_2,\quad
 \sup_{\substack{L\subseteq D\\\dim L=r+1}}\,
 \min_{\substack{z\in L\\\|z\|_1=1}}\|Bz\|_2
 \right\}.
\end{equation}
\end{prop}
\begin{proof}
For \(z\in D\) with \(\|z\|_1=1\), the disjoint mixtures \(p(z)=2z_+\)
and \(p(-z)=2z_-\) in \(\Delta_m\) have targets separated by
\(2Bz\)~\cite{radon,guilbault}. They collide when \(Az=0\), and on any
\((r+1)\)-plane \(L\subseteq D\) Borsuk--Ulam collides the continuous
code of \(Ap(z)\) at an antipodal pair. Subtracting the reading at
\(\mathbf1/m\) gives exact affine inversion when both conditions hold.
\end{proof}

\begin{corollary}[One coordinate short]\label{cor:one-short}
If \(A|_D\) is injective and \(r=m-2\), an affine code and readout attain
the exact minimum error \(\min_{z\in D,\,\|z\|_1=1}\|Bz\|_2\), half the
simplex width~\cite[(1.9)]{gritzmannklee}.
\end{corollary}
\begin{proof}
Take \(L=D\) in \eqref{eq:inscribed}. For a minimizer \(z\) and
\(s_i=\operatorname{sign}(z_i)\), \(M=B-(Bz)s\Tp\) kills \(z\), so
\(\operatorname{rank}(M|_D)\le m-2\); implementing \(Mp\) exactly leaves
error \(\|Bz\|_2|s\Tp p|\le\|Bz\|_2\).
\end{proof}

\paragraph{How many measurements must survive noisy compression?}
For a compact family \(X\subset\BB\), store a fingerprint
\(S(f)\in[0,1]^m\) that depends continuously on the function. The
corrupted reading is \(z=S(f)+e\) with \(\|e\|_\infty\le\eta\), \(0<\eta<1/2\). Put
\(q=\lceil1/(2\eta)\rceil\) and
\[
 D_m(X;\RR)=\inf_{R\in\RR,\,S,H}\ \max_{f\in X,\,\|e\|_\infty\le\eta}
       \|R(H(S(f)+e))-f\|,
\]
where \(H\) is continuous on the attainable noisy codes. Write
\(D_m(X)\) for free prediction. Beating a tolerance means \emph{strictly}
beating it. The \(q\) equal closed cells of \([0,1]\) have centers
reachable from anywhere in their cell. The levels \(k/(q-1)\),
\(0\le k<q\), have disjoint noise intervals. Thus beating \(\varepsilon\)
requires \(q^m\ge P_X(2\varepsilon)\), the largest size of a set with
pairwise distances at least \(2\varepsilon\)~\cite{kolmogorovtikhomirov}.
For finite \(X\) and fixed \(R\) the least length is
\(\lceil\log_q N\rceil\), possibly infinite. Each occupied cell needs
one open \(\varepsilon\)-ball centered in \(R(W_R)\). Conversely encode
the index in a smallest such cover of size \(N\) and issue the center's
weights on its entire noise box.

\emph{Which answers must agree between levels?}
Pull back the closed cells of slot \(i\) to a cover
\(C_{i0},\ldots,C_{i,q-1}\) of \(X\), with only consecutive sets meeting.
Each \(f\) determines a face
\(\Gamma(f)=\prod_i\operatorname{conv}\{k:f\in C_{ik}\}\).
The continuous map \(G(t)=H(((t_i+1/2)/q)_i)\) on the union of these
faces must beat the tolerance everywhere on \(\Gamma(f)\) for target
\(f\), since every point used is reachable.

Conversely, given such covers and \(G\), thicken the sets slightly.
No new intersections appear and the same \(G\) still works on the
enlarged faces. Otherwise a sequence of failures with thickness tending
to zero has a limit failure on an original face by compactness and
finiteness of the faces. Encode each slot by averaging \(k/(q-1)\)
with a partition of unity subordinate to the thickening. Decode its
noisy value to \(k\) throughout each level's noise interval, interpolating
linearly in the gaps. The result stays in the enlarged face, so apply
\(G\). Hence only \(q\) matters at fixed noise.

For a finite list \(b=(b_1,\ldots,b_k)\) write \(M_b(p)=\sum_i p_i b_i\)
on \(\Delta_k\) and \(\mu(b)=d(M_b,\RR)\), the cost of continuously
issuing weights for its blends (Section~\ref{sec:mixtures}).

\begin{theorem}[Fingerprint length at fixed noise]\label{thm:length}
For a prescribed family \(\RR\) and the convex hull \(X\) of a finite
list \(b\) of affine dimension \(d>0\), constants \(c,C>0\) depending
only on \(X,q\) satisfy
\[
 \max\{\mu(b),c q^{-m/d}\}\le D_m(X;\RR)\le\mu(b)+C q^{-m/d}
 \qquad(m\ge0).
\]
Moreover, over all nonempty compact \(X\subset\BB\),
\(\sup_{X,m}\{D_m(X;\RR)-D_m(X)\}=\sup_b\mu(b)\).
\end{theorem}
\begin{proof}
For \(t\in[0,1]\) and \(\ell\ge0\) slots, divide \([0,1]\) into \(q^\ell\)
equal closed bins along a grid walk visiting every vertex once by unit
steps. Stack successive layers in alternating directions, using a single
vertex at \(\ell=0\). For \(C_{ik}\) take the union of bins with \(i\)th
coordinate \(k\). A boundary gives just the joining edge. Assign bin
midpoints to vertices and interpolate along edges. The face test beats
every tolerance above \(1/(2q^\ell)\), and packing \(q^\ell+1\) equally
spaced points gives this same infimum.

Scale affine coordinates into \([0,1]^d\), spend \(\lfloor m/d\rfloor\)
slots on each, and project the estimates onto the coordinate polytope
in Euclidean norm. Projection is nonexpanding and
\(q^{-\lfloor m/d\rfloor}\le q\,q^{-m/d}\).
Norm equivalence gives error at most \(Cq^{-m/d}\) up to slack. Triangulating the polytope on its vertices
gives continuous barycentric weights in \(\Delta_k\). Following these
by a rule approaching \(\mu(b)\) proves the upper bound. Conversely,
zero noise gives \(H\circ S\circ M_b\) on \(\Delta_k\), forcing
\(\mu(b)\). An inscribed affine cube packs
\(\lfloor q^{m/d}\rfloor+1\) levels per axis at spacing at least
\(2c q^{-m/d}\), more points than the \(q^m\) cells. Two admit the same noisy code.
For the supremum identity apply Theorem~\ref{thm:muat} at fixed \(S\)
and take infima. In reverse let \(m\) grow on each hull. Free prediction
then costs arbitrarily little, also on singleton hulls.
\end{proof}

\paragraph{How future requests change the storage requirement.}
The same subjects can require quite different lengths.
\begin{enumerate}
\item \emph{Editing halves storage.} The two unit segments of
Section~\ref{sec:edit} give the maximum-norm square \([0,1]^2\).
At \(\eta=1/5\) (\(q=3\)), spending two slots per endpoint gives
infimum \(1/18\) for free prediction. A \(10\times10\) grid at
spacing \(1/9\) defeats three slots. An edit supplying the first
endpoint leaves one unknown and the same infimum in two slots.
\item \emph{A later architecture request multiplies storage.} On
\(X=\{\pm1\}^n\), take \(\eta=1/4\) and Euclidean tolerance
\(\sqrt{n-1}<a<\sqrt n\). To approximate \(x\) by \(w e_i\),
\(|w|\le1\), the sign of \(x_i\) is necessary and sufficient.
One stored number suffices if \(i\) is known. Otherwise every pair
of sign vectors must be separated, so \(q=2\) forces \(n\) numbers,
attained by storing the bits.
\item \emph{Deferred linear queries force ambient coordinates.} Suppose
both encoder and decoder see a reading \(y\in Y\) determining a
continuously varying orthogonal projector \(P_y\) on \(\R^N\), and let \(k\le N\) be the
fewest continuous real coordinates on
\(M=\{(y,u):P_yu=u,\ \|u\|_2=1\}\) separating \((y,u)\) from \((y,-u)\)
(equivalently, admitting a continuous odd unit vector
\(v(y,u)\in\R^k\)).
\end{enumerate}

Jenkinson Alvarez~\cite[Prop.~27]{alvarez} established the rank-one
threshold with the projector available to the decoder. Which families
of projectors can share one code for all later queries?

\begin{prop}[A common representation for later queries]\label{prop:common}
Encode a unit-ball input \(x\) continuously as \(h(y,x)\in\R^r\) before
a unit-ball query \(a\) arrives. Given \(y,h(y,x),a\), the least code
dimension permitting uniform error below one on \(a\Tp P_y x\) is \(k\),
for arbitrary or continuous decoders. For one fixed rank-\(s\) projector,
\(k=s\); across all rank-\(s\) projectors with \(y=P\) (\(1\le s\le N\)),
\(k=N\).
\end{prop}
\begin{proof}
For \(r<k\), some \((y,u)\in M\) has \(h(y,u)=h(y,-u)\), so query \(a=u\)
faces targets \(\pm1\) and error at least one. At \(r\ge k\), sending
\(h(y,x)=\|P_yx\|_2\,v(y,P_yx/\|P_yx\|_2)\) (zero at \(P_yx=0\)) is
continuous and separates opposite unit projections, so
Proposition~\ref{prop:recovery} gives a continuous decoder of uniform
error strictly below one by compactness. One fixed rank-\(s\) projector
has \(k=s\) by orthonormal coordinates and Borsuk--Ulam on its range.
Across all rank-\(s\) projectors, applying the equivariant frame sphere
theorem of Chan, Chen, Frick and Hull~\cite[Thm.~1.1]{framespheres} to
blocks \(h(P,u_i)-h(P,-u_i)\) on orthonormal \(s\)-frames forces
\(\min\{s,N-r\}\) orthogonal collisions whenever \(r<N\), so \(k=N\)
(attained exactly by \(h(P,x)=Px\)).
\end{proof}

\subsection{Indexing and cross-modal comparison}\label{sec:calibration}

Horwitz et al.~\cite[Sec.~4.2]{horwitz2025atlas} propose the Model
Atlas, a graph of models, their attributes and the transformations
between them. They describe how learning on concatenated responses
avoids ambiguities of parameter order. Take those responses as
coordinates. How much of a model's behavioral neighborhood do they
reveal across architectures without decoding a single weight?

\paragraph{When can one fingerprint stand in for another?}
Let \(S,D\) be continuous fingerprints on compact \(\Theta\) with metric
ranges. Neither need determine the other. How accurately can \(S\)
predict any scalar score of \(D\) that changes by at most the distance in \(D\)?
Write \(d_D(\theta,\phi)\) for the distance between their \(D\)-readings,
and similarly for \(S\). For \(L\ge0\),
\begin{equation}\label{eq:reuse}
 \boxed{\displaystyle
 \max_{\Lip(g)\le1}\ \min_{\Lip(h)\le L}
 \|g\circ D-h\circ S\|_\infty
 =\tfrac12\max_{\theta,\phi}
      \bigl(d_D(\theta,\phi)-L d_S(\theta,\phi)\bigr).}
\end{equation}
Indeed \eqref{eq:L} bounds every score. Choose a maximizing pair.
Distance to the first member's \(D\)-reading realizes the full gap on
that pair. One reference model therefore witnesses the worst loss over
\emph{all} such scores.

\paragraph{How many landmarks suffice?}
On the opening circle the squared distances of \(s_u=(\alpha,\beta)\)
to \(s_{e_1}\) and \(s_d\) are \(1-\alpha\) and \(1-\beta\). The first
ties two orthogonal lines. Together they recover the function exactly,
even though continuous reconstruction by one square still costs one.

Read a continuous response table \(a:\Theta\times K\to\R\) by rows
\(F(\theta)=a(\theta,\cdot)\) to compare models and by columns
\(d(x,x')=\max_\theta|a(\theta,x)-a(\theta,x')|\) to compare inputs.
On a finite \(\delta\)-net \(P\subset K\) for \(d\), the fingerprint
\(s_\theta=(a(\theta,x))_{x\in P}\) satisfies
\[
 \|s_\theta-s_\phi\|_\infty\le D_F(\theta,\phi)
 \le\|s_\theta-s_\phi\|_\infty+2\delta .
\]
Store only the index \(I(s)=(\|s-z\|_\infty)_{z\in Z}\) of distances
to a finite set \(Z\subset\R^P\) of label vectors or reference
fingerprints covering attainable fingerprints within \(\rho\). Then
\[
 \|I(s_\theta)-I(s_\phi)\|_\infty\le D_F(\theta,\phi)
 \le\|I(s_\theta)-I(s_\phi)\|_\infty+2(\delta+\rho),
\]
by the triangle inequality, using a reference within \(\rho\) of the
first row for the upper bound. The sum \(2(\delta+\rho)\) is sharp (test rows \(0\) and
\(\pm(\rho,\rho+\delta)\) on the first coordinate with reference \(0\)).
Any nearest neighbor in the index with margin above \(2(\delta+\rho)\)
is therefore a true behavioral nearest neighbor on the full domain.
By \eqref{eq:reuse}, every nonexpanding score of the full profile can
also be read from this index at slope one with error at most
\(\delta+\rho\). The same example attains the bound.

\paragraph{A smooth index.}
For a nonempty panel replace each distance to \(z\) by
\[
 I_\lambda(s)_z=\lambda^{-1}\log
       \sum_{p\in P}2\cosh\bigl(\lambda(s_p-z_p)\bigr),\qquad\lambda>0 .
\]
This is smooth in the responses and nonexpanding in maximum norm,
since changing \(s\) by at most \(a\) multiplies each exponential
by at most \(e^{\lambda a}\) in either direction. Its excess over
\(\|s-z\|_\infty\) lies in \([0,\lambda^{-1}\log(2|P|)]\) by bounding
the sum by its largest term times the number of terms. Distances
between index rows therefore incur at most this much extra distortion.

\resultparagraph{cl:pairing}{Which probes correspond across modalities?}
For a speech model and a text model, a spoken word and its written
counterpart can elicit scores for the same label. What if their pairing
is uncertain? Let \(U\) be compact metric and
\(\Psi\subset C(U,K)\) a compact family of pairings. Observe a full
response \(f=a(\theta,\cdot)\) and finitely many continuous readings
\(c_i(\psi)\) with coordinate errors at most \(\eta\), with all
\((\theta,\psi)\) allowed. For compact nonempty \(D\subseteq U\), the
exact prediction error for \(f\circ\psi\) on \(D\) is, by \eqref{eq:fiber},
\[
 \boxed{\displaystyle
 \Eo(D)=\tfrac12
   \max_{\substack{\psi,\phi\in\Psi\\
        \|c_i(\psi)-c_i(\phi)\|_\infty\le2\eta\ \text{for all }i}}
     \max_{u\in D} d\bigl(\psi(u),\phi(u)\bigr).}
\]
Sampling \(f\) on the finite \(\delta\)-net \(P\) above adds at most \(\delta\).

\resultparagraph{cl:rotation}{How many anchors determine an orthogonal map?}
Suppose two encoders differ by an unknown orthogonal map
\(A\in\mathrm{O}(h)\). Matched anchors~\cite{anchors} reveal \(A\) on their span.
If noiseless anchors span \(L\subseteq\R^h\), the exact worst-case
error for transferring \(f_v(z)=v\Tp z\) on nonempty \(D\subseteq B_2^h\) is
\[
 \underbrace{\|(I-\Pi_{AL})v\|_2}_{\text{unmatched part of the score}}
 \ \cdot\
 \underbrace{\sup_{x\in D}\|(I-\Pi_L)x\|_2}_{\text{unmatched part of the input}} .
\]
The predictor \(v\Tp A\Pi_L x\) attains this bound. At each \(x\), if both
residuals are nonzero, orthogonal extensions can map the input residual
parallel or antiparallel to the score residual. For \(D=B(B_2^h)\) with
\(B\) a contraction and worst-case unit \(v\), the optimal
\(m<h\) anchors span the top \(m\) left singular directions of \(B\)
with error \(\sigma_{m+1}(B)\), matching Theorem~\ref{thm:size}.

\resultparagraph{cl:labels}{Which labels need names?}
For permutations of \(p\) labels with scores in \([0,1]^p\), marking
written labels by binary anchor vectors read with bit
error \(\eta<1/2\) identifies \(k\) requested scores (\(1\le k\le p\))
using \(\lceil\log_2\min\{p,k+1\}\rceil\) anchors: give each requested
label its own bit string and pool all unrequested labels onto one shared
string~\cite{separation}.

%% file: geometry.tex
\section{Converging behaviors and representational geometry}\label{sec:geometry}

Huh et al.~\cite{platonic} marshal evidence that models trained on
different objectives and modalities come to represent the world in
increasingly similar ways. I approach their Platonic Representation
Hypothesis from the other side of the network. If two learners come
to give the same answers, what must they have in common inside?
The criterion below concerns the family. Whether training drives a
particular pair toward agreement is a separate question.

Compare continuous feature maps \(h\) of possibly different widths on
matched inputs \(x,x'\in K\) by their Gram kernels
\[
                 G_h(x,x')=\langle h(x),h(x')\rangle .
\]
This representation ignores orthogonal changes of coordinates while
recording scale. In the minimum-norm linear setting of Saxe et
al.~\cite[Eq.~(18)]{saxe2019semantic}, the output Gram matrix is the
matrix square of the hidden one, so its positive square root recovers
\(G_h\). On any compact family of models, identification at exact
agreement already gives uniform stability. This is the qualitative
version of the comparison in \eqref{eq:reuse}.

\begin{lemma}[Agreement of two profiles]\label{lem:profiles}
Let \(F,G\) be continuous maps from the compact metric space \(\Theta\)
into metric spaces, with profile distances \(D_F,D_G\). The following
are equivalent.
\begin{enumerate}[label=\textup{(\roman*)}]
\item For every sequence of pairs in \(\Theta\),
\(D_F(\theta_j,\phi_j)\to0\) implies \(D_G(\theta_j,\phi_j)\to0\).
\item Equal \(F\)-profiles imply equal \(G\)-profiles.
\item \(G=\Phi\circ F\) for some continuous \(\Phi\) on \(F(\Theta)\).
\end{enumerate}
\end{lemma}
\begin{proof}
Constant pairs give (ii) from (i). Put
\(\omega_{G\mid F}(t)=\max_{D_F(\theta,\phi)\le t}D_G(\theta,\phi)\).
As \(t\downarrow0\), maximizing pairs have a subsequence converging to a
pair with equal \(F\)-profiles, so (ii) forces \(\omega_{G\mid F}(t)\to0\).
Hence \(\Phi(F(\theta))=G(\theta)\) is well defined and uniformly
continuous, giving (iii), which implies (i) by compactness of
\(F(\Theta)\).
\end{proof}

When a finite behavioral fingerprint \(F\) is observed with additive
errors in a closed norm ball of radius \(\eta\), two reading balls meet
precisely when their centers lie within \(2\eta\), so \eqref{eq:fiber}
on \(K\times K\) gives exact minimax Gram-prediction error
\(\omega_{G\mid F}(2\eta)/2\).

Neither direction between behavior and Gram geometry is automatic. On
\([-1,1]\), hidden features \(x\) and \(|x|\) produce identical squared
outputs \(x^2\) while their Gram kernels disagree at \((-1,1)\).
Conversely, feature \(x\) with opposite readout weights \(\pm1\) shares
one Gram kernel \(xx'\) while realizing opposite behaviors.

\paragraph{Which behaviors does a shared geometry transfer?}
For an encoder \(h\) bounded by \(M\), let
\(\mathcal L_h=\{x\mapsto w\Tp h(x):\|w\|_2\le1\}\) be its family of
bounded linear readouts~\cite[compare][]{harvey2024}.

\begin{lemma}[Transfer of linear readouts]\label{lem:transfer}
Let \(h,g\) be continuous maps on \(K\) into possibly different
finite-dimensional Euclidean spaces with \(\|h(x)\|_2,\|g(x)\|_2\le M\),
and let \(D\) be the Hausdorff distance in uniform norm between
\(\mathcal L_h\) and \(\mathcal L_g\). Then
\[
                    D^2\le\|G_h-G_g\|_\infty\le 4MD.
\]
\end{lemma}
\begin{proof}
On any finite panel \(x_1,\ldots,x_m\), score vectors form a compact
convex set with support function \(s_h(a)=\|\sum_i a_i h(x_i)\|_2\).
Put \(C=\|G_h-G_g\|_\infty\). For \(\|a\|_1\le1\),
\((s_h(a)-s_g(a))^2\le|s_h(a)^2-s_g(a)^2|\le C\), so separating
hyperplanes show each finite-panel score vector of \(h\) lies within
\(\sqrt C\) in maximum norm of the set for \(g\). Compactness of the
closed unit ball gives the finite intersection property over all panels,
yielding one matching head on all of \(K\) and \(D^2\le C\).
Conversely \(|s_h(a)-s_g(a)|\le D\) on \(a_\pm=(1,\pm1)/2\) for any two
inputs \(x,x'\); polarization \(G_h(x,x')=s_h(a_+)^2-s_h(a_-)^2\)
with scores bounded by \(M\) gives \(C\le4MD\).
\end{proof}

For uniformly bounded features, convergence of Gram kernels is thus
equivalent to vanishing-error transfer of every bounded linear readout,
and for a fixed encoder pair the transferred head can vary continuously
with the source head at any positive slack (Proposition~\ref{prop:affine}).
On the planar circle of page one all four distances coincide:
\[
 \|s_u-s_v\|_2=\|f_u-f_v\|_\infty
 =\|G_{h_u}-G_{h_v}\|_\infty
 =d_{\rm H}(\mathcal L_{h_u},\mathcal L_{h_v})
 =\sqrt{1-(u\Tp v)^2}.
\]
\paragraph{Can the panel fix a common coordinate system?}
Identifiability~\cite{sussmann} and continuous canonicalization
\cite{frames} pose distinct questions. Write the hidden responses to matched inputs as columns of
\(A\in\R^{d\times m}\). If the same \(d\) columns \(A_I\) stay
invertible, take \(A_I=QR\) with \(Q\) orthogonal and \(R\) upper
triangular with positive diagonal. The Gram matrix \(C=A\Tp A\)
determines \(R\) by \(R\Tp R=C_{I,I}\), then determines
\(Q\Tp A=(R\Tp)^{-1}C_{I,:}\) continuously. The result is unchanged
by any orthogonal change of hidden coordinates. Full rank alone
does not suffice. On the basis inputs of page one \(A=u\Tp\)
always has rank one, yet a continuous one-row factor of \(C=P\)
would solve the half-turn.

\paragraph{What if the linear readout is fitted by ridge regression?}
Fix \(\lambda>0\) and minimize
\(m^{-1}\sum_{i=1}^m(w\Tp h(x_i)-y_i)^2+\lambda\|w\|_2^2\) without
intercept on samples \(S\in(K\times[-1,1])^m\), writing \(p_h(x\mid S)\)
for the fitted prediction.

\begin{lemma}[One training example at a time]\label{lem:ridge}
Under Lemma~\ref{lem:transfer} with \(C=\|G_h-G_g\|_\infty\), let \(B\)
be the supremum of \(|p_h(x\mid S)-p_g(x\mid S)|\) over \(x\in K\) and
all common samples \(S\) of any size \(m\ge1\), and let \(b\) restrict
to singletons \((s,1)\). Then
\[
       \frac{\lambda C}{(\lambda+M^2)^2}
       \le b\le B\le(\lambda^{-1}+M^2\lambda^{-2})C .
\]
\end{lemma}
\begin{proof}
A singleton gives \(p_h(x\mid s)=G_h(x,s)/(G_h(s,s)+\lambda)\), whence
\((1-p_h(s\mid s))G_h(x,s)=\lambda p_h(x\mid s)\). Subtracting the
identity for \(g\) and using \(1-p_h(s\mid s)\ge\lambda/(M^2+\lambda)\)
proves the lower bound. For arbitrary \(m\), the normal equations give
\(p_h(x\mid S)=z_h\Tp(A_h+\lambda I)^{-1}t\) where \(t=(y_i/\sqrt m)_i\),
\(A_h=(G_h(x_i,x_j)/m)\) and \(z_h=(G_h(x,x_i)/\sqrt m)\); here \(\|t\|_2\le1\),
\(\|z_h-z_g\|_2\le C\), and \(\|A_h-A_g\|_{\op}\le C\), so the resolvent
identity bounds the prediction gap~\cite[compare][Prop.~1]{cortes2010}.
\end{proof}

For instance, fit the features \(x\) and \(|x|\) above on the single
example \((1,1)\). At \(-1\) they predict \(-1/(1+\lambda)\) and
\(1/(1+\lambda)\), exposing a difference that all squared outputs hid.

Both hypotheses matter. An unpenalized intercept absorbs singleton
labels at zero weight, while ridgeless minimum-norm interpolation on
\((\delta e_1,e_1)\) versus \((\delta e_2,e_1)\) at label \(\delta\)
predicts \(1\) versus \(0\) on the second point even as \(C=\delta\to0\).

\paragraph{What does an intervention reveal?}
Probing asks what can be read out~\cite{belinkovprobing}. Interventions
ask how the computation uses it~\cite{geigerintervention}.
Return to the opening square. Two output probes recover every ordinary
output \emph{and} the entire hidden Gram kernel \(x\Tp P x'\). Now
add one to the hidden activation at \(e_1\) before squaring. The
output becomes
\[
             G_u(e_1)=(u_1+1)^2=1+P_{11}+2u_1 .
\]
The models \(u=e_1\) and \(u=-e_1\) have identical behaviors and
identical Gram kernels, yet return \(4\) and \(0\) under the
intervention. Output and Gram fingerprints leave uniform error \(2\)
(attained by \(1+P_{11}\)); one signed internal probe \(h_u(e_1)=u_1\)
reduces the intervention error to zero. Does that same reading
also suffice to choose weights continuously for one square?
Section~\ref{sec:extra} answers both questions together.

%% file: mixtures.tex
\section[The finite mixture criterion]{Approximating the functions behind the behaviors\sectionposition\\from their fingerprints alone}\label{sec:mixtures}

Fast weights~\cite{schmidhuber1992fast}, hypernetworks~\cite{ha2017hypernetworks}
and generators of policies~\cite{faccio2022goals} let one model produce
parameters for another. Chen and Chen~\cite{chen} and DeepONet~\cite{lu} show how to learn an
operator from sampled functions. Sarangi et al.~\cite[Thm.~16]{sarangi}
give a finite-probe approximation theorem for functionals and operators
on their compact families of multilayer perceptrons and attention stacks.
The operator predictor sees a fingerprint \(y\) of layer activations and
the evaluation input \(x\). Even a joint network
starting with \(\sigma(Ay+Bx+b)\) can issue weights in advance.
Write \(b+Ay\) as the bias and keep \(B\) and all subsequent layers.
HyperDeepONet~\cite{hyperdeeponet} explicitly uses a hypernetwork to
generate the target network's parameters.

Now let the recipient specify the output architecture. The two readings
on page one suffice for exact reconstruction with two squares. What
guarantee remains if the recipient can run only one square?

Fix a nonempty family \(\RR\) of continuous models \(R:W_R\to\BB\).
Take \(\BB=C(K,\R)\) with the uniform norm on a nonempty compact
metric space \(K\). Consider the following guarantee. For every nonempty
compact metric space \(Y\), every \(F\in C(Y\times K,\R)\) and every
\(\varepsilon>0\), there are \(R\in\RR\) and \(H\in C(Y,W_R)\) with
\[
 \boxed{\displaystyle
       \sup_{y\in Y,\,x\in K}\big|F(y,x)-R(H(y))(x)\big|<\varepsilon .}
\]
At reading \(y\) the rule must commit before \(x\) arrives. With slack,
each good answer works nearby. Compactness leaves finitely many.
On overlaps, blend their behaviors. Can weights follow the proportions?

Return to an arbitrary real normed space \(\BB\). For any finite
list \(b=(b_1,\ldots,b_m)\) in \(\BB\), even one with unrealizable
entries, recall \(M_b(p)=\sum_i p_i b_i\) on the simplex \(\Delta_m\).
Compare
\[
 E_b=\inf_{p:Y\to\Delta_m}\Loss(M_b\circ p),\qquad
 \mu(b)=\inf_{R\in\RR,\,H\in C(\Delta_m,W_R)}
               \max_{p\in\Delta_m}\|R(H(p))-M_b(p)\|.
\]
For \(E_b\), choose the proportions separately at each reading.
For \(\mu(b)\), give the proportions themselves to the generator.
One continuous weight rule must follow them all.

\begin{theorem}[Meta Universal Approximation Theorem]\label{thm:muat}
The following are equivalent.
\begin{enumerate}[label=\textup{(\roman*)}]
\item For every finite list in \(\BB\) and every \(\varepsilon>0\),
one architecture \(R\in\RR\) and one continuous map
\(H:\Delta_m\to W_R\) give \(\|R(H(p))-M_b(p)\|<\varepsilon\)
for all \(p\in\Delta_m\). Equivalently, every list has \(\mu(b)=0\).
\item Every compact problem of Section~\ref{sec:errors} has \(\sel=\Eo\).
\item Every such problem with \(Oj=Ok\Rightarrow T_j=T_k\) has \(\sel=0\).
\end{enumerate}
For every problem and every list,
\[
                    \Eo\le\sel\le E_b+\mu(b).
\]
For each list some problem attains the upper gap. In fact
\begin{align}
 \sup_{J,O,T}\bigl(\sel-E_b\bigr)&=\mu(b),\label{eq:local}\\
 \sup_{J,O,T}\bigl(\sel-\Eo\bigr)&=\sup_{m\ge1,\ b\in\BB^m}\mu(b).
 \label{eq:excess}
\end{align}
Both left sides range over all the compact problems above.
\end{theorem}

\begin{proof}
\emph{From local answers to one rule.}
Suppose each reading \(y\in Y=O(J)\) admits a choice \(c_y\) with
jointly continuous loss \(\phi(j,c_y)<a\) on its entire fiber.
The bad readings \(O\{j:\phi(j,c_y)\ge a\}\) form a compact set
missing \(y\), so \(c_y\) works nearby. Strict slack matters.
For the identity on \([0,1]\) constant zero fits exactly only at zero.

The local choices in the Leray--Schauder construction
\cite{zappala,yp1983} give a useful form of approximate selection
\cite{michael}. Take a finite such cover \(U_i\) with choices \(c_i\).
Normalize \(d(y,Y\setminus U_i)\) to sum to one, using one for an
empty complement. The coefficients \(\lambda_i\) are Lipschitz
since the denominator has positive minimum. At \(Oj\) all active
\(c_i\) work for \(j\). If each task's strict feasible set is convex
in a normed space, the Lipschitz blend \(y\mapsto\sum_i\lambda_i(y)c_i\)
works too. Continuity and compactness keep its worst loss below \(a\).

Apply this twice. For \(a>E_b\) blend proportions with loss
\(\|M_b(p)-T_j\|\), giving \(\Es(M_b)=E_b\). For \(a>\Eo\)
blend behaviors with loss \(\|c-T_j\|\). The choices supply a
finite list \(b\) with \(\Eo\le E_b<a\), so \(\inf_b E_b=\Eo\).

\emph{The identity as a test.}
For any continuous model \(A:X\to\BB\) on compact metric \(X\),
\eqref{eq:substitute} gives \(\sel-\Es(A)\le d(A,\RR)\).
Take \(J=X\), \(O=\mathrm{id}_X\), \(T=A\). Returning \(x\) itself
costs zero in \(A\), so this problem attains the bound, even if the
infimum defining \(d\) is unattained.

At \(A=M_b\) this is \eqref{eq:local} since \(d(M_b,\RR)=\mu(b)\),
with the simplex itself attaining the gap. Now
\(\sel-\Eo=\sup_b(\sel-E_b)\). Interchanging the two suprema
proves \eqref{eq:excess}. Thus (i) implies (ii) by \eqref{eq:three}.
Equal targets on each fiber give \(\Eo=0\), so (ii) implies (iii).
In (iii) take \(O=\mathrm{id}_{\Delta_m},\ T=M_b\) to get (i).
\end{proof}

For the boxed guarantee take \(O=\mathrm{id}_Y\) and \(T_y=F(y,\cdot)\)
in (iii). Uniform continuity makes \(T\) continuous. Conversely take
\(Y=\Delta_m\) and \(F(p,x)=\sum_i p_i b_i(x)\) to get (i).

\emph{Can one translator serve every probe?}
Fix \(R\). Assign continuous \(H_Z(p):Z\to W_R\) to each continuous
probe \(p:Z\to X\) on compact metric \(Z\). Compatibility with
precomposition forces \(H_Z(p)=H_X(\mathrm{id}_X)\circ p\)
by applying it to \(\mathrm{id}_X\circ p\) (Figure~\ref{fig:lift}).
The translator \(H_X(\mathrm{id}_X)\) therefore serves every probe.
Its worst error already occurs at the identity. The theorem allows
each problem its own rule, yet the identity still forces the full cost
of translation. This is the same extremal argument as in metric
Yoneda~\cite[p.~154]{lawvere} and Proposition~\ref{prop:replace}.

\paragraph{Two limits of the universal test.}
Suppose there is \emph{one} integer \(0\le q<\dim\BB\) such that every
\(W_R\) injects continuously into \(\R^q\). Then (iii) fails.
Take \(O=T\) to be the identity on the unit sphere of a
\((q+1)\)-plane in \(\BB\). Compose any continuous rule with the
injection. Borsuk--Ulam forces equal weights at antipodes, hence
error at least one.

If on each simplex the family of \(R\circ H\) with \(H\) continuous
is closed under positive rescaling, \(\mu(tb)=t\mu(b)\) for \(t>0\).
The unrestricted supremum is zero or infinite. For a fixed list
\eqref{eq:local} stays finite and sharp.

\paragraph{Does the generator need the proportions?}
No. Given the blend itself, reconstruction on the convex hull of
\(b\) still costs \(\mu(b)\). Indeed \(E_b=0\) gives the upper
bound, and any such rule works from \(p\) by first forming \(M_b(p)\).
Thus (i) is equivalent to reconstructing every nonempty compact
\(K\subset\BB\) to arbitrary accuracy. When the output family consists
of all continuous maps from \(\R^r\) to \(\BB\), this reconstruction
cost on a compact convex \(C\) is the continuous nonlinear \(r\)-width
of \(C\)~{\renewcommand*{\multicitedelim}{\addsemicolon\space}%
\cites[Eq.~(1.4)]{nonlinear}[\S1]{stable}}.

\paragraph{From continuous maps to neural networks.}
The role of continuous parameter selection in approximation
\cite{kainen,yarotsky17} also arises in hypernetwork complexity
\cite{galanti} and constrained readouts~\cite{kratsios2020readout}.
Uniform density in \(C(Y,W_R)\) for a compatible metric preserves the
infimum by continuity of \(R\) at the compact image \(H(Y)\).
For compact \(Y\subset\R^m\) and Euclidean weights apply
\cite[Thm.~1]{leshno} coordinatewise. One hidden layer of unrestricted
width with biases, linear readout and continuous nonpolynomial
activation suffices, including ReLU, GELU, SiLU, \(\tanh\) and sigmoid.
If \(W_R\subset\R^p\) admits a continuous retraction from an open
neighborhood, approximate \(H\) in \(\R^p\) and retract.

\begin{corollary}[Parallel output models]\label{cor:parallel}
Suppose the family can aggregate parallel branches. That is, for any
finite list of realized behaviors it can realize their weighted average
with weights continuous in the proportions \(p\). Then
Theorem~\ref{thm:muat}(i) holds if
and only if individual realizable behaviors are dense in \(\BB\).
\end{corollary}
\begin{proof}
Singleton lists require density. Given density, approximate each \(b_i\)
within \(\delta\), freeze these models and generate the proportions.
The blend costs at most the largest individual error.
\end{proof}
Kratsios's meta-universal approximation theorem
\cite[Eq.~(22), Thm.~4.1]{kratsios2021mixturesvone} builds in softmax
mixtures of probability-valued maps. Theorem~\ref{thm:muat} asks what
happens even when the prescribed family lacks a mixing operation.

\resultparagraph{cl:neural}{A neural form.}
Take continuous nonpolynomial activations \(\sigma,\tau\) and nonempty compact
\(Y\subset\R^m,\ K\subset\R^n\). For every \(F\in C(Y\times K,\R)\)
and \(\varepsilon>0\), some \(N\), fixed \(w_i\in\R^n,\ b_i\in\R\)
and shallow \(\tau\)-network \(H:Y\to\R^N\) as above satisfy
\[
 \sup_{y\in Y,\,x\in K}
 \left|F(y,x)-\sum_{i=1}^N H_i(y)\,\sigma(w_i\Tp x+b_i)\right|<\varepsilon .
\]
Blend to within \(\varepsilon/3\) as in Theorem~\ref{thm:muat}
and approximate each entry within \(\varepsilon/3\) by a shallow
\(\sigma\)-network~\cite{chen,lu}. Concatenating their units \(g_i(x)=
\sigma(w_i\Tp x+b_i)\) gives continuous coefficients \(a_i(y)\).
Put \(M=\sum_i\|g_i\|_\infty\). Choose \(H\) with
\(\delta=\max_i\|H_i-a_i\|_\infty<\varepsilon/[3(1+M)]\).
The total error from replacing the coefficients is at most
\(M\delta<\varepsilon/3\).

\subsection{Why two at a time is insufficient and the exact cost of mixing squares}\label{sec:orient}

Observation and noisy probe recovery were settled two tasks at a time (Proposition~\ref{prop:recovery} in Section~\ref{sec:pairs}). Low-loss paths between checkpoints~\cite{garipov,ainsworth2023gitrebasin}
test models two at a time. Could every pair pass while a three-way
mixture fails?

In the complex plane \(\mathbb C\), take \(R(w)=w^2\). Every line
segment admits a continuous square root: take a continuous argument in
a half-plane if the segment misses zero, or join roots along the two
rays at zero. Thus every two-way mixture has zero error. Yet on the
triangle spanned by the three cube roots of unity, the inscribed circle
\(|z|=1/2\) winds once around zero while a root direction \(e^{i\theta}\)
makes half a turn. For any continuous \(w(z)\), the real function
\(\theta\mapsto\operatorname{Re}(e^{-i\theta}w(e^{2i\theta}/2))\)
reverses sign and vanishes somewhere, forcing error at least \(1/2\)
(attained everywhere by \(\sqrt{z+1/2}\)).

Even a single continuous rule across all edges already pays a sharp
geometric price on the squared projections of page one. Take unit
vectors \(u_1,\ldots,u_m\) in \(\R^n\), \(n\ge2\), and set
\(b_i(x)=(u_i\cdot x)^2\) in uniform norm over \(x\in S^{n-1}\).
The hypernetwork sees \(p\in\Delta_m\) and returns one vector \(w(p)\),
with or without the cap \(\|w(p)\|_2\le1\).

\begin{theorem}[Choosing signs]\label{thm:sign}
Choose a direction \(v_i\in\{u_i,-u_i\}\) for each line. Then
\[
   \boxed{\displaystyle \mu(b)=
      \tfrac14\min_{v_i=\pm u_i}\ \max_{i,j}\|v_i-v_j\|_2^2 .}
\]
For optimal signs the linear generator \(w(p)=\sum_i p_i v_i\)
attains this bound. Testing only mixtures of at most two entries
at a time gives the same minimum, provided one continuous generator
serves the entire union of the edges.
\end{theorem}

\begin{proof}
Fix \(x\) and put \(a_i=v_i\cdot x\). Using the midrange in place of the
mean gives
\[
   \sum_i p_i a_i^2-\Big(\sum_i p_i a_i\Big)^2
     =\operatorname{Var}_p(a_i)
     \le\tfrac14(\max_i a_i-\min_i a_i)^2
     \le\tfrac14\max_{i,j}\|v_i-v_j\|_2^2 .
\]
Conversely, suppose a continuous generator on the edges has error
\(e<1\). At each vertex orient \(v_i\) so that \(w(e_i)\cdot v_i>0\)
by testing \(x=u_i\). On the connected spherical cap
\(v_i\cdot x>\sqrt e\), the response \(w(e_i)\cdot x\) cannot vanish,
so it stays positive. If \(\|v_i-v_j\|>2\sqrt e\), test the edge at
\(x=(v_i-v_j)/\|v_i-v_j\|\). Since
\(v_i\cdot x=-v_j\cdot x=\tfrac12\|v_i-v_j\|>\sqrt e\), the generated
linear response changes sign and vanishes somewhere along the edge,
where the target equals \(\tfrac14\|v_i-v_j\|^2>e\), a contradiction.
\end{proof}

\paragraph{Computing the signs and the finite half-turn.}
Join every pair with weight \(|u_i\cdot u_j|\), take a maximum spanning
tree, and orient each child to have nonnegative dot product with its
parent~\cite{harary,asano,hoppe}. If the smallest oriented dot product
is \(-c<0\), every tree edge on the path joining that pair has weight at
least \(c\), forming a signed cycle whose negative product is invariant
under all sign flips. Hence optimal signs are polynomial-time computable.

\begin{corollary}[A finite half-turn]\label{cor:halfturn}
For a single square and every \(m\ge1\), equally spaced planar lines attain
\[
          \boxed{\displaystyle
          \max_{u_1,\ldots,u_m}\mu(b)=\cos^2\!\left(\frac{\pi}{2m}\right).}
\]
\end{corollary}
\begin{proof}
One entry is exact, and nonnegative oriented dots cost at most \(1/2\).
Otherwise follow the negative cycle above by successive short turns of
at most \(\arccos c\) to reach the opposite of the start in at most
\(m\) steps: \(\pi\le m\arccos c\), so
\(\mu(b)=(1+c)/2\le\cos^2(\pi/(2m))\)~\cite[see also][Cor.~6]{jiang}.
Planar lines at angles \(j\pi/m\) reverse direction after \(m\) steps,
forcing some adjacent pair to angle at least \(\pi-\pi/m\).
\end{proof}

\paragraph{Three lines separate all three errors.}
Take planar lines at \(0^\circ,60^\circ,120^\circ\) in \(V\subseteq\R^n\).
Any single edge can be oriented \(60^\circ\) apart for error \(1/4\).

\begin{figure}[H]
\centering
\ifdefined\pdfxform
\begin{adjustbox}{max width=\linewidth}
\begin{tikzpicture}[x=1cm,y=1cm,>=stealth,line join=round,font=\small]
  \begin{scope}[shift={(0,0.22)}]
    \draw[black!22] (0,0) circle (1.22);
    \foreach \a in {0,60,120} \draw[black!38] (\a:1.34)--(\a:-1.34);
    \draw[->,very thick] (0,0)--(0:1.22) node[right=2pt] {\(A\,(0^\circ)\)};
    \draw[->,very thick] (0,0)--(60:1.22) node[right=3pt] {\(B\,(60^\circ)\)};
    \draw[->,very thick] (0,0)--(120:1.22) node[left=3pt] {\(C\,(120^\circ)\)};
    \draw (0:.40) arc (0:60:.40);
    \draw (60:.48) arc (60:120:.48);
    \node[font=\scriptsize] at (22:.64) {\(60^\circ\)};
    \node[font=\scriptsize] at (100:.68) {\(60^\circ\)};
    \draw[dashed,very thick] (120:1.22)--(0:1.22);
    \draw[thin,black!65] (0.04,0.68) -- (0.04,1.42);
    \node[font=\scriptsize\bfseries] at (0.04,1.60) {\(120^\circ\) chord (\(\sqrt{3}\))};
    \fill (0,0) circle (1.5pt);
    \node[font=\footnotesize\bfseries] at (0,-1.96) {(a) Three fixed lines};
    \node[font=\scriptsize,black!75] at (0,-2.26) {two \(60^\circ\) turns force one \(120^\circ\) jump};
  \end{scope}

  \begin{scope}[shift={(8.25,0.22)}]
    \coordinate (vA) at (-1.75,-0.92);
    \coordinate (vB) at (1.75,-0.92);
    \coordinate (vC) at (0,1.58);
    \coordinate (vM) at (0,-0.08);

    \fill[black!5] (vA) -- (vB) -- (vC) -- cycle;
    \draw[thick] (vA) -- (vB) -- (vC);
    \draw[very thick,dashed] (vA) -- (vC);
    \node[font=\scriptsize,anchor=east] at (-1.12,.43) {joint cost \(3/4\)};
    \draw[dashed,thin,black!55] (vA) -- (vM) (vB) -- (vM) (vC) -- (vM);

    \foreach \pt/\ang/\dx/\dy/\ly/\lbl in {
      vA/0/-1.12/0.16/0.54/{A\,(0^\circ)},
      vB/60/1.12/0.16/0.54/{B\,(60^\circ)},
      vC/120/1.15/0.02/-0.54/{C\,(120^\circ)}
    } {
      \fill (\pt) circle (2.2pt);
      \begin{scope}[shift={($(\pt)+(\dx,\dy)$)}]
        \draw[dashed,thin,black!45] (0,0) circle (0.16);
        \draw[thick,fill=black!8,domain=0:360,samples=64]
          plot (\x:{0.16 + 0.27*cos(\x-\ang)*cos(\x-\ang)}) -- cycle;
        \node[font=\scriptsize\bfseries] at (0,\ly) {\(\lbl\)};
      \end{scope}
    }

    \begin{scope}[shift={(vM)}]
      \fill[white] (0,0) circle (0.52);
      \draw[black!22,thin] (0,0) circle (0.48);
      \path[fill=black!12,even odd rule]
        (0,0) circle (0.325)
        plot[domain=0:360,samples=64] (\x:{0.18 + 0.29*cos(\x-30)*cos(\x-30)}) -- cycle;
      \path[pattern=north east lines,pattern color=black!40,even odd rule]
        (0,0) circle (0.325)
        plot[domain=0:360,samples=64] (\x:{0.18 + 0.29*cos(\x-30)*cos(\x-30)}) -- cycle;
      \draw[very thick] (0,0) circle (0.325);
      \draw[thick,dashed,domain=0:360,samples=64]
        plot (\x:{0.18 + 0.29*cos(\x-30)*cos(\x-30)}) -- cycle;
    \end{scope}
    \node[font=\scriptsize,black!75,fill=white,inner sep=1.2pt] at (0,-0.92) {each edge alone \(1/4\)};
    \node[font=\scriptsize\bfseries,fill=white,inner sep=1.2pt] at (0,-1.34) {centroid cost \(1/2\)};

    \node[font=\footnotesize\bfseries] at (0,-1.96) {(b) Radial blend simplex \(\Delta_3\)};
    \node[font=\scriptsize,black!75] at (0,-2.26) {one choice of signs for all three edges};
  \end{scope}
\end{tikzpicture}
\end{adjustbox}
\else
\includegraphics[width=\linewidth]{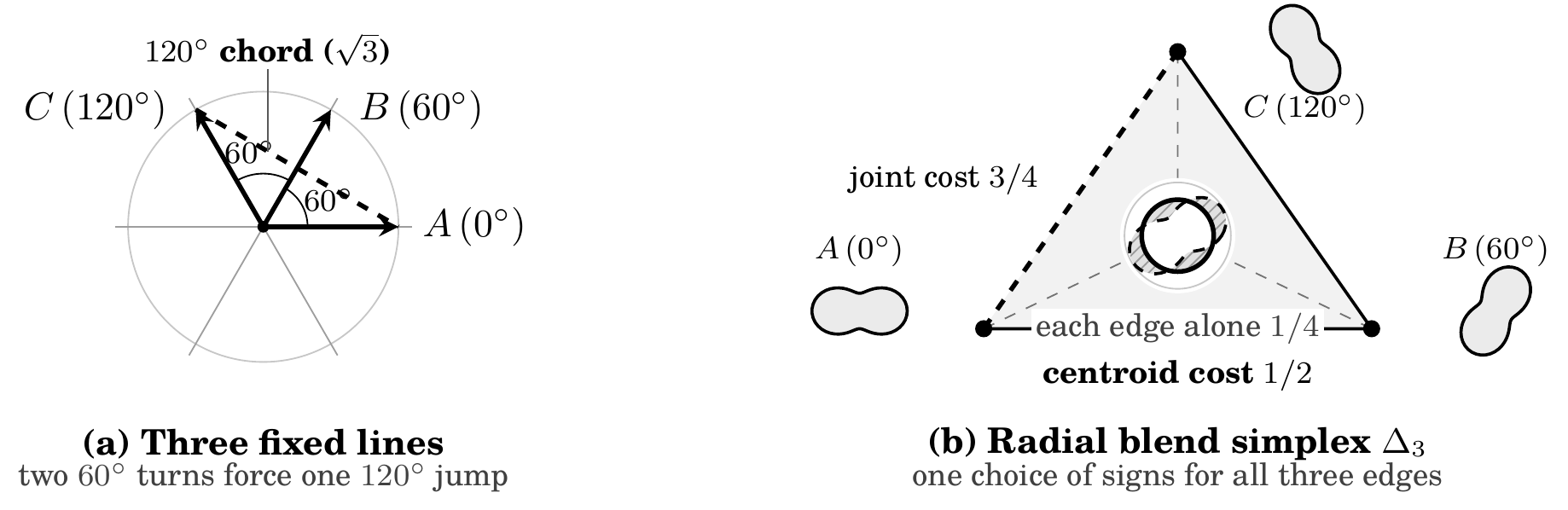}
\fi
\caption{Separate pairs or one rule? (a) The signs shown make
\(AC\) the long chord. Reversing one arrow moves the long chord or
makes all three long. (b) Each edge considered alone costs \(1/4\).
The centroid forces representation error \(1/2\). One continuous
rule on all three edges costs \(3/4\), already forced along the
long pair for its choice of signs.}\label{fig:signs}
\end{figure}

Exact proportions give \(\Eo=0\). Pointwise, keeping the leading
eigenvector of \(\sum_i p_i u_i u_i\Tp\) discards eigenvalues at most
\(1/2\) (attained at the centroid \(\Pi_V/2\)), while Figure~\ref{fig:signs}
and Theorem~\ref{thm:sign} force \(\Es=3/4\):
\[
                (\Eo,\Er,\Es)=(0,1/2,3/4).
\]
In the coordinates \(z=(2\alpha-1)+i(2\beta-1)=e^{2i\theta}\) of page one,
these three lines are precisely the cube roots of unity: subtracting
\((1-|z|)I_V/2\) from the blended projector realizes error \(1/2\) with
continuously varying \emph{behaviors}, while choosing the \emph{weights}
continuously costs the last quarter.

\resultparagraph{cl:dim}{How many behaviors must be blended at once?}
For integers \(d\ge0\), let \(\mu^{[d]}(b)\) be the mixture error for one
continuous rule on \(\Sigma_d^m=\{p\in\Delta_m:\#\{i:p_i>0\}\le d+1\}\).
Refining the open cover in Theorem~\ref{thm:muat} to multiplicity at most
\(d+1\) when \(\dim Y\le d\)~\cite[Def.~1.1]{robinsonDim}, and testing
\(Y=\Sigma_d^m\) for the converse, gives
\[
 \sup_{J,O,T:\,\dim Y\le d}(\sel-\Eo)
       =\sup_{m\ge1,\ b\in\BB^m}\mu^{[d]}(b).
\]

\paragraph{What changes on a quarter-turn?}
Take \(u=(\cos\theta,\sin\theta)\) for \(0\le\theta\le\pi/2\).
The nonnegative square roots of the diagonal of \(P=uu\Tp\) give one
continuous square with \(\Es=0\). Yet \(\inf_b(E_b+\mu(b))=1/2\):
any list within \(E_b\) of both endpoints includes their midpoint
\(1/2\) within \(E_b\) in its hull, forcing \(\mu(b)\ge1/2-E_b\), while
fine arc lists have diameter \(\sqrt2\) and \(\mu(b)=1/2\).
The universal test charges for an unused chord. Lemma~\ref{lem:task}
isolates the cost of the requested arc. Section~\ref{sec:literature}
will recover it by blending only neighboring lines.

%% file: editing.tex
\section{Reconstruction, editing and retained models}\label{sec:edit}

\subsection{Convex weight sets and retained base models}\label{sec:affine}
A linear head on fixed features blends behaviors by blending weights,
whereas averaging \(u\) and \(-u\) in a single square destroys their
common behavior.

\begin{prop}[Convex error sets]\label{prop:affine}
In Section~\ref{sec:errors}, let \(W\) be a convex subset of a real
normed space and \(R\) affine. Then \(\Es=\Er\). More generally the
equality holds whenever, for each task \(j\) and each \(e>\Er\),
the strict error set \(\{w\in W:\|R(w)-T_j\|<e\}\) is convex.
\end{prop}
\begin{proof}
For \(a>\Er\), apply the Lipschitz partition-of-unity blend in the proof
of Theorem~\ref{thm:muat} directly to locally valid weights \(w_i\) with
loss \(\|R(w)-T_j\|\). Convexity keeps the blended weights inside every
active strict error set, and compactness keeps the uniform loss below
\(a\). Let \(a\downarrow\Er\).
\end{proof}

Without convexity, interpreting \(\lambda_i(y)\) as sampling
probabilities over \(w_i\) still gives worst-draw infimum \(\Er\) with
continuous probabilities and jumping weights. Even \(\Es=0\) need not
be attained: for \(R(w)=(w-1)_+-(-w-1)_+\),
\(H_\delta(t)=t+\operatorname{clip}(t/\delta,-1,1)\) achieves uniform
error \(\delta>0\) on \([-1,1]\), yet unique preimages jump from \(-1\)
to \(1\) across zero.

\paragraph{What changes when the original network remains available?}
Standalone synthesis evaluates \(R(H(S(\theta),q))\). Editors such as
ROME~\cite{meng2022rome} and adapter generators such as Text-to-LoRA and
Doc-to-LoRA~\cite{charakorn2025texttolora,charakorn2026doctolora} retain
the base model \(\theta\) and evaluate \(R(\theta+\Delta(S(\theta),q))\).
A zero update preserves every response with \emph{no} probes, and equal
fingerprints can produce distinct outputs through \(\theta\).

Keeping the base model can even reverse which probe matters. On
the two unit coordinate segments \(D=([0,1]\times\{0\})\cup(\{0\}\times[0,1])\),
set \(F_{u,v}(x)=\s((1+u)x_1+(1+v)x_2-1)\) with \(\s(s)=\max(0,s)\),
where endpoint probes read \(u,v\in[0,1]\). To construct the edit
\(F_{q,v}\) from scratch with \(q\) supplied, only \(v\) is needed.
If the base model already supplies \(F_{u,v}\), then the required
output correction on \(D\) satisfies
\[
        F_{q,v}-F_{u,v}=F_{q,0}-F_{u,0},
\]
which depends only on \(u\). To rebuild, measure what stays.
To correct the original, measure what changes.

How much can continuity cost for a direct parameter update
\(w\in W\) on a retained base? Let \(G:J\times W\to\BB\) be jointly
continuous, and write \(e,c\) for the infima of
\(\sup_j\|G(j,H(Oj))-T_j\|\) over arbitrary and continuous rules
\(H:Y\to W\)~\cite[compare][Sec.~4]{soups}.

\begin{lemma}[Retained weights]\label{lem:residual}
Let \(W\) be convex in a Euclidean ball of radius \(t\). If
\(G(j,\cdot)\) is differentiable on a neighborhood of the ball with
\(M\)-Lipschitz derivative uniformly in \(j\), then \(c-e\le Mt^2/2\).
If each \(G(j,\cdot)\) is \(A\)-Lipschitz on \(W\), then \(c-e\le At\).
Both bounds are sharp.
\end{lemma}
\begin{proof}
For \(a>e\), blend locally feasible updates \(w_i\) into
\(\bar w=\sum_i\lambda_i(Oj)w_i\) as in Proposition~\ref{prop:affine}.
The output blend \(\sum_i\lambda_i G(j,w_i)\) lies within \(a\) of
\(T_j\); Taylor expansion of \(G(j,w_i)\) about \(\bar w\) cancels the
linear term and leaves
\[
 \left\|G(j,\bar w)-\sum_i\lambda_i(Oj)G(j,w_i)\right\|
 \le \tfrac M2\sum_i\lambda_i(Oj)\|w_i-\bar w\|_2^2
 \le \tfrac M2t^2 ,
\]
while under \(A\)-Lipschitzness the gap is at most
\(A\sum_i\lambda_i\|w_i-\bar w\|_2\le At\). Let \(a\downarrow e\).
Approximating \(M(|b|+t)^2/2\) by \(M(b+w)^2/2\) (or \(A(|b|+t)\) by
\(A|b+w|\)) over observed \(b\in[-t,t]\) with \(|w|\le t\) gives \(e=0\)
via \(w=\pm t\), whereas any continuous \(b+w(b)\) vanishes somewhere,
attaining \(Mt^2/2\) and \(At\).
\end{proof}

\subsection{Reconstruction and editing from the same probes}
Return to Figure~\ref{fig:lift} with \(u,v,q\in I=[0,1]\). Compare two
families. First, on the two rays \(D\), reconstruct or edit \(F_{u,v}\)
inside the coupled receiving architecture
\(G_{\alpha,\beta}(x)=\s(\alpha(x_1+\beta x_2)-1)\); continuity across
\(I^2\) forces \((\alpha,\beta)=(1+q,(1+v)/(1+q))\). Second, on
\(X\in[-1,1]^{2\times2}\) (indexed by \(0,1\)) and \(|s|\le1\), take
\[
  L_w(X)=X_{00}+w_1 X_{01}+w_2 X_{10}+w_3 X_{11},\qquad
  N_w(X,s)=\tfrac12\{\s(L_w(X)+s)+\s(L_w(X)-s)\},
\]
with subjects \(B_{u,v}=N_{(v,u,uv)}\) probed at \((E_{10},0),(E_{01},0)\)
to read \(u,v\).

\begin{prop}[Reconstruction and editing from two probes]\label{prop:copy-edit}
Given noisy readings \(u+\delta_1,v+\delta_2\) with
\((\delta_1,\delta_2)\in[-\eta,\eta]^2\), put \(\dd=\min(\eta,1/2)\).
Under uniform loss, \(\Eo,\Er,\Es\) coincide in every cell below, and
the edit column remains valid when the first probe is removed:
\begin{center}
\begin{tabular}{@{}lcc@{}}
\toprule
Subject & Reconstruction & Edit at fixed \(q\)\\
\midrule
Two rays \(F\) & \(\dd\) & \(\dd\)\\
Bilinear \(B\) & \(4\dd-2\dd^2\) & \((1+q)\dd\)\\
\bottomrule
\end{tabular}
\end{center}
\end{prop}
\begin{proof}
Intersect the reading noise intervals with \(I\) to form continuous
feasible intervals \([u_-,u_+],[v_-,v_+]\) of lengths at most \(h=2\dd\),
replacing the first by \([q,q]\) for an edit. On the rays at most one
coordinate is active per input, so midpoint weights achieve \(h/2=\dd\),
matching the endpoint gap at reading \(1/2\). For \(B\), average the
opposite feasible-box corners \(w^-=(v_-,u_-,u_-v_-)\) and
\(w^+=(v_+,u_+,u_+v_+)\); \(1\)-Lipschitz rectification and
\(|X_{ij}|\le1\) bound the uniform error by \(\|w^+-w^-\|_1/2\), which
equals the exact fiber half-gap on the all-ones matrix at \(s=0\).
Evaluating \((1+q)(v_+-v_-)/2\) and maximizing
\([(1+u_+)(1+v_+)-(1+u_-)(1+v_-)]/2=[4-(2-h)^2]/2\) at \([1-h,1]^2\)
yields the table.
\end{proof}

At \(\eta=0.1\) and \(q=1/2\), requesting the edit instead of full
reconstruction cuts the bilinear minimax error from \(0.38\) to \(0.15\)
while rendering the first probe dispensable (whereas dropping that probe
for reconstruction costs at least \(1/2\) even noiselessly). Naive
midpoint multiplication on \([0,1]^2\) gives \((1/2,1/2,1/4)\) and error
\(7/4>3/2\); Appendix~\ref{app:weights} restores the exact minimax error
\(3/2\) inside the tied two-parameter family \(w_3=w_1w_2\) and
constructs explicit mesh-\(1/m\) ReLU hypernetworks achieving uniform
edit errors \(5/(4m^2)\) on \(F\) and \(1/(8m^2)\) on \(B\).

Moreover, one architecture-agnostic rule \(((u,v),q)\mapsto(v,q,qv)\)
maps corresponding two-probe fingerprints from \emph{either} \(F_{u,v}\)
or \(B_{u,v}\) into \(B_{q,v}\), collapsing the \(u\)-axis of behavioral
weight space under the edit metric \(\max_{q\in I}\|B_{q,v}-B_{q,v'}\|_\infty=2|v-v'|\).
If instead the subject allows either interaction sign \(1\pm uv\) on
\(X_{11}\), the two axis probes leave reconstruction error \(1\), and a
third probe at \((E_{00}+E_{11},0)\) restores exact reconstruction.

%% file: exchange.tex
\section{Exchange laws between information and architecture}\label{sec:quadratic}

\subsection{Three sharp errors for a factor}
One square realizes each line. In the plane, writing its weights
continuously from the fingerprint required two squares. Does a second
square still suffice for rank-one targets in a hundred dimensions?

Fix \(n\ge2\) and \(r\ge1\). Let \(\PP=\{uu\Tp:u\in S^{n-1}\}\).
A task \((P,\alpha,t)\in\PP\times[0,1]^2\) with \(|t-\alpha|\le\eta\)
supplies \(P\) exactly (from \(n(n+1)/2\) basis and pairwise outputs)
and a noisy reading \(t\) of the gain \(\alpha\):
\[
       O(P,\alpha,t)=(P,t),\qquad T_{P,\alpha,t}(x)=\alpha\,x\Tp P x
       \quad(x\in S^{n-1}).
\]
The output model sums \(r\) bias-free squares capped at \(b\ge0\):
\(W=\{D\in\R^{r\times n}:\|D\|_{\op}^2\le b\}\) and \(R(D)(x)=\|Dx\|_2^2\).

\begin{theorem}[Three sharp errors]\label{thm:three}
Put \(\dd=\min\{\eta,1/2\}\) and \(c=\max\{\dd,1-b\}\).
All three infima are attained, with
\begin{equation}\label{eq:law}
 \boxed{\quad \Eo=\dd,\qquad \Er=c,\qquad
 \Es=\begin{cases}1&r<n,\\ c&r\ge n.\end{cases}\quad}
\end{equation}
\end{theorem}
\begin{proof}
At \(t=1/2\), both gains \(1/2\pm\dd\) are admissible and differ by
\(2\dd\) at \(x=u\), forcing \(\Eo\ge\dd\); \(\widehat\alpha(t)=t\)
(for \(\eta\le1/2\), else \(1/2\)) attains \(\dd\) via
\(\widehat\alpha(t)x\Tp Px\). At \(\alpha=t=1\), the cap forces error at
least \(1-b\); clipping \(g(t)=\min\{\widehat\alpha(t),b\}\) keeps
\(|\alpha-g(t)|\le c\), and placing \(\sqrt{g(t)}\,u\Tp\) in the first
row for either choice of \(u\) attains \(\Er=c\).

For continuous selection with \(r<n\), \(u\mapsto H(uu\Tp,1)u\in\R^r\)
is continuous and odd, so Borsuk--Ulam~\cite{borsuk} forces a zero on
\(S^{n-1}\); there \(\alpha=t=1\) and \(x=u\) give error one, attained
by \(D=0\). For \(r\ge n\), padding \(\sqrt{g(t)}\,P\) with zero rows
is continuous and achieves \(c\).
\end{proof}

For \(r<n\), the price of approximating all lines is already visible
on finite lists. Let \(\mu_r\) use \(r\) unit-capped rows. Each
\(m\)-line list costs at most \(\cos^2(\pi/(2m))<1\) by
Corollary~\ref{cor:halfturn}, using just one row. Yet a finite
\(\delta\)-net of lines has \(E_b\le\delta\) for the unit-gain
reconstruction problem. Theorems~\ref{thm:muat} and~\ref{thm:three}
force \(\mu_r(b)\ge1-\delta\). The supremum is one, attained by
no finite list.

\paragraph{Parametrization, base dimension and low-rank adapters.}
If the hypernetwork returns the rank-\(\le r\) positive semidefinite
Gram matrix \(M=D\Tp D\) directly for \(x\Tp M x\), both parametrizations
represent identical function classes, yet \(M(P,t)=g(t)P\) achieves
\(c\) continuously for every \(r\ge1\). At unit gain and cap,
forming \(D\Tp D\) costs zero. Recovering factors continuously from
the matrix costs one for \(r<n\). Even a single scalar output bias
changes this answer. Where \(Du=0\), the biased output at \(u\)
is no greater than at any perpendicular unit input, while the two
targets are one and zero. The constant \(1/2\) is therefore optimal.

\resultparagraph{cl:two}{Two rows in a hundred dimensions.}
For complex factors and reference atlases see~\cite{qaenthrix}.
For real lines over compact \(Y\) of covering dimension \(d\), a
continuous family of rank-one projectors \(P(y)\) needs at most \(d+1\)
rows in \emph{any} ambient dimension \(n\): refine the open cover
\(\{P_{jj}>0\}\) to multiplicity at most \(d+1\) with Lipschitz
partition coefficients \(\lambda_i\), choose distinct Vandermonde vectors
\(a_i=(1,t_i,\ldots,t_i^d)\Tp\in\R^{d+1}\) so any \(d+1\) are linearly
independent, and normalize \(D=\sum_i\lambda_i a_i e_{j_i}\Tp P\) by its
nonvanishing Frobenius norm without ever choosing a global sign.

\begin{corollary}[Generated LoRA factors]\label{cor:adapter}
For the vector low-rank update target \(\alpha Px\) and output model
\(UVx\)~\cite{lora} with \(U\in\R^{n\times r}\), \(V\in\R^{r\times n}\)
and \(\|UV\|_{\op}\le b\), all three sharp values in \eqref{eq:law} hold
in worst Euclidean norm over unit inputs.
\end{corollary}
\begin{proof}
Testing \(x=u\) gives the gain and cap bounds; \(V=H,U=H\Tp\) gives
\(UV=g(t)P\) at \(r\ge n\), while for \(r<n\) the odd map
\(u\mapsto V(uu\Tp,1)u\) vanishes somewhere on \(S^{n-1}\).
\end{proof}

\subsection{When a probe replaces a neuron, and when extra information buys nothing}\label{sec:extra}

\resultparagraph{cl:saving}{The largest saving over all output models.}
Let a richer fingerprint \(x\in X\) determine \(y=\pi(x)\) by a
continuous surjection between compact metric spaces. Suppose \(y\)
already determines the continuous target \(f(y)\). Prediction is exact
and the representation errors agree. The richer fingerprint may still
allow a continuous choice of weights. Write \(e_X(R)\) and \(e_Y(R)\) for the two
selection errors. Then
\[
 \max_R\{e_Y(R)-e_X(R)\}
   =\inf_{S\in C(Y,X)}\max_{y\in Y}\|f(y)-f(\pi(S(y)))\|.
\]
This is the substitution proof of Proposition~\ref{prop:replace} with
subject \(x\), fingerprint \(\pi\) and profile \(f\circ\pi\). Only
the weight argument is needed, so any norm works. Appending \(h(y)\)
continuously gives the section \(S(y)=(y,h(y))\) and saves nothing.
To help, the new reading must distinguish some subjects with the same
old reading and hence the same target.

\paragraph{The Schwarz genus exchange law.}
Let \(P(y)\) be a continuous family of rank-one orthogonal projectors in
\(\R^n\) over nonempty compact metric \(Y\), and let
\(E=\{(y,u)\in Y\times S^{n-1}:uu\Tp=P(y)\}\) carry both signs.
Let \(k\le n\) be the \emph{Schwarz genus} of the double cover
\(E\to Y\)~\cite{schwarz,karasev,smale}: the fewest open charts covering \(Y\)
with continuous local unit sections \(u\). For a continuous panel
\(\phi:E\to\R^m\) (\(m\ge0\)), let \(k_\phi\) be the corresponding genus
over the attainable readings \(Z_\phi=\{(y,\phi(y,u)):(y,u)\in E\}\).

\begin{theorem}[What extra readings buy]\label{thm:readings}
On unit inputs, the best uniform error of a free continuous prediction
of the intervened output \((u\Tp x+1)^2\), optimizing over \(m\)-probe
panels, is \(2\) for \(m<k\) and \(0\) for \(m\ge k\). To reconstruct
the original \((u\Tp x)^2\) with \(r\ge1\) unit-capped bias-free squares
from a fixed panel \(\phi\), the minimum uniform error is \(1\) for
\(r<k_\phi\) and \(0\) for \(r\ge k_\phi\), with
\[
 \boxed{\min_\phi k_\phi=\max\{1,k-(m-1)_+\}.}
\]
On all lines in \(\R^n\) (\(y=P\)), \(k=n\) and the minimum row count is
\(r_{\min}(m)=\max\{1,n-(m-1)_+\}\): the first extra scalar reading
saves no row, and each subsequent reading up to \(n\) replaces one row.
\end{theorem}
\begin{proof}
A partition of unity \(p_i\) on \(k\) local sign charts with sections
\(u_i\) yields the \(k\)-row factor \(\sqrt{p_i}\,u_i\Tp\); conversely,
normalizing each row of an exact factor wherever nonzero yields local
sign charts. A factor \(D\) gives an odd unit vector \(Du\) on \(E\).
Conversely, subtract any separating tuple at opposite signs and normalize
to get an odd unit vector \(v\). Then \(vu\Tp\) agrees at both signs
and descends to an exact factor on \(Y\). Thus \(k\) is also the fewest
real coordinates that continuously separate opposite signs, as in
Proposition~\ref{prop:common}. Fewer probes force a sign
collision with intervened outputs \(4\) versus \(0\) at \(x=u\) (error
\(2\), attained by \(1+x\Tp P(y)x\)), while \(k\) separating probes
invert \((y,u)\) continuously by compactness.

On \(Z_\phi\), error below one forces \(Hu\ne0\), so
\(v=Hu/\|Hu\|_2\in S^{r-1}\) is continuous on \(E\) and reverses sign
wherever \(\phi(y,u)=\phi(y,-u)\); normalizing \(HP/\|HP\|_F\) then
makes reconstruction exact, proving the \(k_\phi\) threshold. For
\(m\ge1\), storing the last reading in the norm via
\((\phi_1,\ldots,\phi_{m-1},\exp(\phi_m)v)\in\R^{r+m-1}\) separates
signs on \(E\): matching tuples have equal last-block lengths, hence
equal \(\phi\) and opposite \(v\), which is impossible. Thus
\(r+m-1\ge k\), so \(m=1\) still requires \(r\ge k\).

For \(m=0\) use a \(k\)-row factor \(D\) on \(Y\). For \(m\ge1\)
split off its first
\(\ell=\min(m,k)\) rows \(B\) above tail \(C\), read \(a=Bu\), set
\(z=\|a\|_2^2\), and return the \((1+k-\ell)\)-row division-free matrix
\[
 H=\begin{pmatrix}a\Tp B\\[2pt]\sqrt{1+z}\,C\end{pmatrix},
 \qquad H\Tp H=(z^2+(1+z)(1-z))P=P.
\]
On all lines \(D=P\) makes \(H\) smooth in \((P,a)\) and Theorem~\ref{thm:three}
fixes \(k=n\).
\end{proof}

\resultparagraph{cl:requests}{One panel for two requests.}
To both predict the intervened response \(G_u(x)=(u\Tp x+1)^2\) on a
\(p\)-dimensional subspace \(V\subseteq\R^n\) (\(1\le p\le n\)) and
reconstruct \(f_u\) on all lines with \(r\) squares, the exact number of
extra continuous scalar probes is \(m=\max\{p,n-r+1\}\).
Antipodes on the unit sphere of \(V\) require \(p\) readings by
Borsuk--Ulam. Reconstruction requires \(r+m-1\ge n\) once \(m\ge1\).
Read the first \(m\) signed coordinates in a basis starting on \(V\).

\resultparagraph{cl:noisy}{When do noisy activations still save rows?}
Observe \(P=uu\Tp\) and \(z=Au+e\) with \(\|e\|_2\le\eta\).
Count \(d=\#\{i:\sigma_i(A)>\eta\}\). Reconstruction still costs zero
or one at threshold \(r_{\min}(d)\). Indeed \(z=A_du\) for the rank-\(d\)
truncation is admissible everywhere and contains only \(d\) readings.
Conversely, when \(d>0\), invert the retained modes in a right singular
basis to estimate \(a=u_{1:d}\) within
\(\|\tilde a-a\|_2\le\eta/\sigma_d(A)<1\). Stack
\(\tilde a\Tp P_{1:d}\) above the remaining rows of \(P\).
If those rows vanish, \(\|a\|_2=1\) and \(\tilde a\Tp a>0\).
Normalize the nonzero stack. For \(d=0\) use \(P\).

For the intervention on unit inputs in \(V\), the exact prediction error is
\[
      2\max_{\|u\|_2=1,\,\|Au\|_2\le\eta}\|\Pi_V u\|_2
      \qquad(\max\emptyset=0).
\]
Indeed \(P\) leaves only the signs of \(u\). Their noisy readings overlap
precisely when both allow \(z=0\). Their intervened outputs differ by
\(4u\Tp x\), so \eqref{eq:fiber} gives the formula. Even at positive
noise, \(A=I\) and \(\eta<1\) leave no ambiguity.

\subsection{Parallel branches, switching and ReLU width}\label{sec:relu}

\paragraph{How many parallel branches suffice?}\label{sec:copies}
Corollary~\ref{cor:parallel} allows arbitrarily many branches.
Fix \(Y=O(J)\) of covering dimension \(d=\dim Y\). What can a fixed
number of copies of the same model guarantee?

\begin{prop}[Parallel branches]\label{prop:parallelcount}
Consider \(k\ge1\) parallel branches \(\sum_{j=1}^k p_j(y)R(w_j(y))\)
with all weights \(w_j:Y\to W\) and proportions \(p:Y\to\Delta_k\)
continuous on \(Y\). Across all normed spaces \(\BB\), path-connected
weight spaces \(W\), continuous models \(R:W\to\BB\) and compact problems with \(O(J)=Y\), the branch infimum is
at most \(\Er(R)\) if and only if
\[
 \boxed{k\ge 1+\dim Y.}
\]
\end{prop}
\begin{proof}
\emph{How can a branch change its mind?}
For \(a>\Er(R)\), refine a finite cover by neighborhoods with constant
valid weights to multiplicity at most \(d+1\). Lay the lengths of a
subordinate partition of unity end to end in \([0,1]\). With two
intervals and marks at \(1/3\) and \(2/3\), only one mark at a time
can be close to the moving cut. Its branch can fall silent and move
continuously to the next weight while the other branch carries the answer.

In general put \(t_j=j/(k+1)\), let \(q_j\) be the distance from
\(t_j\) to the nearest cut, including the endpoints, and take
\(\tau=1/(4(k+1))\)~\cite[compare][]{ostrand}. At most \(d\) distinct
interior cuts occur. Each is strictly within \(2\tau\) of at most one
mark. Thus \(k>d\) leaves some \(q_j\ge2\tau\). Choose paths from an
idle weight to the local weights. Branch \(j\) follows its interval's
path at parameter \(\min(1,q_j/\tau)\), returning to idle at a cut.
It is continuous since only finitely many paths occur. Blend in
proportion to \((q_j-\tau)_+\). Only valid weights contribute.

\emph{Why that many?}
If \(k\le\dim Y\), choose a finite open cover \(U_i\) admitting no
open refinement of multiplicity at most \(k\). With a subordinate
partition \(\varphi_i\), read \(y\) itself and request the vector
\(T_i(y)=2\varphi_i(y)/\max_j\varphi_j(y)-1\) in the maximum norm.
Put \(\varepsilon=1/(k+1)\). Choose a finite \(\varepsilon/2\)-net
\(v_l\) in \(T(Y)\). On a closed interval let
\(R(t)=\sum_l(1-|t-2l|)_+v_l\) visit these vectors one at a time,
returning to zero between visits. Then \(\Er\le\varepsilon/2\).

Every \(k\)-branch blend \(B=\sum_l\beta_l v_l\) has continuous
coefficients \(\beta_l\ge0\) summing to at most one, with at most
\(k\) positive at once. Error below \(\varepsilon\) at a coordinate
where \(T_i=1\) forces \(\sum_l\beta_l>1-\varepsilon=k\varepsilon\).
Thus the open sets \(\{\beta_l>\varepsilon\}\) cover \(Y\).
Fix \(i(l)\) with \((v_l)_{i(l)}=1\). On the \(l\)th set,
\(B_{i(l)}\ge2\beta_l-1\), hence \(T_{i(l)}>-1\). This set lies in
\(U_{i(l)}\), giving the forbidden refinement.
\end{proof}

\paragraph{How do readings, rows and switches trade off?}
A switch sees the reading and selects one of \(N\) continuous rules
before \(x\) arrives. It may switch discontinuously.

\begin{lemma}[Readings, rows and switching]\label{lem:resource}
For the squares of Theorem~\ref{thm:readings}, let rule \(j\) have
\(r_j\ge1\) rows and put \(R_*=\sum_j r_j\). The minimum uniform error
is zero when the corresponding test passes, and one otherwise.
\[
\begin{array}{ll}
 \text{Fixed panel }\phi & R_*\ge k_\phi\\
 m\text{ freely designed readings}& R_*+(m-1)_+\ge k\\
 \text{All lines, noisy panel }Au+e &R_*+(d-1)_+\ge n,\quad
 d=\#\{i:\sigma_i(A)>\eta\}.
\end{array}
\]
In particular, equal widths give \(R_*=Nr\).
\end{lemma}
\begin{proof}
Stack the rules into \(F\). Below error one, \(Fu\ne0\) at every
reading, so \(FP/\|FP\|_F\) is one continuous exact factor.
Conversely split any such factor into blocks of the given sizes,
padding with zero rows as needed. Their squared Frobenius norms
sum to one. Divide each block by the larger of its Frobenius norm
and \(1/\sqrt N\), then select a block of largest original norm.
All rules are continuous contractions. The chosen block is exact
since all its rows lie on the same line. Apply
Theorem~\ref{thm:readings} and Claim~\ref{cl:noisy}.
\end{proof}

\paragraph{Does the obstruction rely on squaring?}
Keep \(P(y)=uu\Tp\) and request \(\sqrt{x\Tp P(y)x}=|u\Tp x|=(u\Tp x)_++(-u\Tp x)_+\)
on the closed unit ball. Two ReLU units represent each line individually,
exchanging slots when \(u\) reverses.

\begin{corollary}[Sharp ReLU width with biases]\label{cor:relu}
For \(N_y(x)=b(y)+\sum_{i=1}^h c_i(y)\sigma(w_i(y)\Tp x+a_i(y))\) with
all parameters continuous in \(y\) and any nondecreasing \(\sigma\),
if \(h\le k\) the minimum uniform error for \(|u\Tp x|\) is \(1/2\).
For ReLU (\(\sigma(t)=t_+\)), the minimum drops to \(0\) for all
\(h\ge k+1\).
\end{corollary}
\begin{proof}
Constant \(1/2\) attains \(1/2\). Beating \(1/2\) rules out monotonicity
along \(-u,0,u\), so \(s=A(y)u\) (where row \(i\) of \(A\) is
\(c_i w_i\Tp\)) must contain both strict signs. For an isometry
\(Q:\R^{h-1}\to\mathbf1^\perp\subset\R^h\), \(M(y)=Q\Tp A(y)P(y)=(Q\Tp s)u\Tp\ne0\),
so \(M/\|M\|_F\) is a continuous \((h-1)\)-row factor of \(P\), forcing
\(h-1\ge k\). Conversely, at \(h=k+1\), let \(v_i\Tp\) be the zero-sum
rows of \(QD\) for a \(k\)-row factor \(D\); then
\(2\sum_i(v_i\Tp x)_+/(\sum_i\|v_i\|_2)=|u\Tp x|\) continuously.
\end{proof}

\paragraph{Neuron order alone can obstruct continuity.}
Even without sign ambiguity, discrete neuron-slot permutations create an
independent barrier. Rotate the vertices \(u_0,u_1,u_2\) of an
equilateral triangle in \(\R^2\) by \(\theta\) and set
\(f_\theta(x)=\sum_{i=0}^2(u_i(\theta)\Tp x-1/2)_+\) on the unit disk;
observing \(f_\theta\) is topologically equivalent to observing
\(\theta\bmod 2\pi/3\).

\begin{lemma}[Three moving ReLU units]\label{lem:cycle}
Allow an affine skip and \(h\) ReLU units,
\(g_\omega(x)=c_0+c\Tp x+\sum_{j=1}^h a_j(w_j\Tp x+b_j)_+\). Width
three represents every \(f_\theta\) exactly, yet every continuous
width-three rule on \(\R/(2\pi/3)\mathbb Z\) has uniform error at least
\(1/128\). Width four admits an exact continuous rule.
\end{lemma}
\begin{proof}
Slice across ridge \(i\) at \(x=(1/2+s)u_i+tJu_i\) (\(|s|\le h_0=1/32\),
\(|t|\le1/4\), \(J\) a quarter-turn), where \(f_\theta(x)=s_+\). Error
below \(h_0/4=1/128\) forces non-vanishing second differences in \(s\)
at every \(t\), hence an interior kink from some unit covering a
\(t\)-interval of length at most \(2h_0|w_j\Tp u_i|/|w_j\Tp Ju_i|\).
Covering length \(1/2\) with three units forces a normal line \(\R w_j\)
within \(\arctan(12h_0)<\pi/6\) of each \(\R u_i\). Those three angular
neighborhoods are disjoint, assigning one unit continuously to each
vertex across \([0,2\pi/3]\), contradicting the cyclic shift at
\(2\pi/3\). At width four, one zero-coefficient spare unit shuttles
coefficients cyclically via \(3\to4,2\to3,1\to2,4\to1\) across four
subintervals~\cite{simsek21}. While a coefficient is zero its slot
can move to the next ridge. This closes the path in ordered weights.
\end{proof}

\paragraph{Which symmetries survive a change of activation?}
Consider the position-wise feed-forward map in a Transformer
\cite[Sec.~3.3]{transformer}, allowing also an affine skip,
\[
              x\longmapsto Ax+b+C\,\sigma(Wx+a).
\]
For any coordinatewise activation, replacing \((W,a,C)\) by
\((\Pi W,\Pi a,C\Pi\Tp)\) with a permutation matrix \(\Pi\)
preserves every output. With ReLU or GELU this leaves the same question
of ordering the hidden units. There is also a factor obstruction
independent of monotonicity. For the target \(|u\Tp x|\), if \(Wu=0\)
the block is affine on \([-u,u]\). Its value at zero is the average
of its endpoint values, forcing error at least \(1/2\). Thus beating
\(1/2\) continuously requires at least \(k\) rows by normalizing \(WP\).

For GELU~\cite{gelu}, \(\sigma(t)=t\Phi(t)\) with \(\Phi\) the standard
normal distribution function. Since
\(\sup_s|s|\,\Phi(-|s|)<\infty\), \(\sigma(ct)/c\) approaches \(t_+\)
uniformly as \(c\to\infty\). The \(k+1\) ReLU units above therefore
give arbitrarily small error with \(k+1\) GELU units. This leaves
width \(k\) open here. The bounds concern the indicated block acting
on \(x\). Additional paths through attention or other layers change
the class of functions under test.

%% file: testing_design.tex
\section{What can a test reveal?}\label{sec:mean}
\subsection{What an average can hide}
Every continuous generator with \(r<n\) rows fails somewhere on
\(S^{n-1}\). How often must it fail? In three dimensions one row can be
exact on \(99\) percent of lines and still incur error one on another.
Take \(P=uu\Tp\) with \(u\) uniform on \(S^{n-1}\) at unit gain and cap
without noise, measure worst-input loss
\(\ell_H(P)=\sup_{\|x\|_2=1}|\|H(P)x\|_2^2-x\Tp Px|=\|H(P)\Tp H(P)-P\|_{\op}\),
and control the operator-norm Lipschitz constant of the generated weight
matrix:
\[
 m_r(L)=\inf\{\mathbb E_u\,\ell_H(uu\Tp):
       H:\PP\to\R^{r\times n},\ \sup_P\|H(P)\|_{\op}\le1,\ \Lip(H)\le L\}.
\]

\begin{theorem}[Mean error at a fixed sensitivity]\label{thm:mean}
For \(1\le r<n\) there are positive constants \(c_r,C_{n,r}\) such that
for all \(L\ge4\),
\[
                  c_r L^{-r}\ \le\ m_r(L)\ \le\ C_{n,r}L^{-r}.
\]
For \(r\ge n\), \(m_r(L)=0\) for all \(L\ge1\).
\end{theorem}
\begin{proof}
On any great \(r\)-sphere, the odd map \(F(u)=H(uu\Tp)u\in\R^r\) has a
zero \(v\)~\cite[compare][Sec.~2]{waist}. The bound
\(\|uu\Tp-vv\Tp\|_{\op}\le2\|u-v\|_2\) gives
\(\|F(u)\|_2\le(2L+1)\|u-v\|_2\), hence loss at least \(3/4\) at
\(x=u\) throughout the spherical cap of chordal radius
\(\rho=1/(4L+2)\), whose normalized area is \(\gtrsim\rho^r\). Rotating
the \(r\)-sphere uniformly over \(S^{n-1}\) proves the lower bound.

For the upper bound let \(A\) keep the first \(r\) coordinates, set
\(\tau=2/L\), and return
\[
                H_\tau(P)=\frac{AP}{\max\{\tau,\|AP\|_{\op}\}} .
\]
Then \(\Lip(H_\tau)\le2/\tau=L\), \(\|H_\tau(P)\|_{\op}\le1\), and the
loss is \((1-\|Au\|_2^2/\tau^2)_+\). Since \(\|Au\|_2^2\sim
\mathrm{Beta}(r/2,(n-r)/2)\), integrating its density up to
\(\tau^2\le1/4\) bounds the failure probability and mean loss by
\(C_{n,r}L^{-r}\). For \(r\ge n\), padding \(H(P)=P\) is exact at \(L=1\).
\end{proof}

\paragraph{How can a test miss an error of one?}
For \(n=3,r=1\), \(s=|u_1|\) is uniform on \([0,1]\). Thus \(H_\tau\)
has mean loss \(2\tau/3\) and errs only for \(s<\tau\)
(Figure~\ref{fig:mean}). At \(\tau=0.01\) a hundred independent
uniform tests miss the entire region with probability \(0.99^{100}\),
about \(37\%\). A loop of lines lifting to a path from \(u\) to
\(-u\) must meet \(u_1=0\). More generally, along any such loop the
signed alignment of \emph{any} continuous single row must vanish.
A finite sample of the loop can still miss the zero.
\input{mean-figure}

\subsection{What a finite test can certify}\label{sec:finite-tests}

On any finite set of distinct readings, every weight assignment is
continuous. The order of two decisions determines whether a finite
test can expose a continuity barrier. Is the bound on weight sensitivity
fixed \emph{before} or \emph{after} the test is chosen?

For scalar behaviors on compact metric \(K\), compact metric weights
\(W\), a finite test \(S=\{(j_i,x_i)\}_{i=1}^m\subset J\times K\), and
a modulus of continuity \(\omega\) on weights, put
\[
 q(S,\omega)=\min_{w_1,\ldots,w_m\in W}
           \max_i |R(w_i)(x_i)-T_{j_i}(x_i)|,
 \quad d_W(w_i,w_l)\le\omega(d_Y(Oj_i,Oj_l))\ \forall i,l .
\]

\begin{theorem}[Two orders of testing]\label{thm:order}
For every such problem,
\[
 \boxed{\quad \Er(R)=\sup_S\inf_\omega q(S,\omega),\qquad
              \Es(R)=\inf_\omega\sup_S q(S,\omega).\quad}
\]
For Euclidean readings and convex compact Euclidean \(W\), both
identities hold using linear moduli \(\omega(t)=L_{\rm wt}t\) alone.
\end{theorem}
\begin{proof}
At fixed \(\omega\), any \(\omega\)-continuous rule incurs at least
\(e=\sup_S q(S,\omega)\); conversely, closed pairwise modulus and
pointwise error-\(e\) sets in the compact product \(W^Y\) have the
finite intersection property by minimizing on finite tests, yielding one
\(\omega\)-continuous rule on \(Y\), while every continuous rule on
compact \(Y\) admits a modulus. Taking \(\inf_\omega\) inside \(\sup_S\)
leaves only consistency at equal readings, whose compactness limit is
\(\Er(R)\). On convex compact Euclidean \(W\), the Lipschitz partition
blends of Theorem~\ref{thm:muat} approximate any continuous \(H\)
uniformly, restricting \(\omega\) to linear slopes.
\end{proof}

Without compactness, weights can escape every finite test. For instance, \(R(w)(x)=(1-|(1+|w|)x-1|)_+\) against zero
on \([0,1]\) has \(\Er=\Es=1\), yet sufficiently large \(|w|\) vanishes
on any prescribed finite test. For Euclidean readings, compact convex
Euclidean weights and fixed \(L_{\rm wt}\) and a
\(\delta\)-net \(S\) of \((Oj,x,T_j(x))\), Kirszbraun extension~\cite{kirsz}
and projection onto \(W\) bracket the slope-\(L_{\rm wt}\) optimum within
\(q(S,L_{\rm wt})\le e(L_{\rm wt})\le q(S,L_{\rm wt})+\delta+\rho((1+L_{\rm wt})\delta)\)
for evaluation modulus \(\rho\), using the maximum metric for the
net and the sum metric for evaluation.

\resultparagraph{cl:slope}{The same signs govern mixtures and slopes.}
On \(m\ge2\) distinct lines \(P_i=u_i u_i\Tp\) tested at \(x_i=u_i\),
exact fits by a single unit-capped square force \(v_i=\pm u_i\) and
\(\|v_i-v_j\|_2^2/\|P_i-P_j\|_{\op}^2=(1-\|v_i-v_j\|_2^2/4)^{-1}\), so
the signs minimizing Theorem~\ref{thm:sign}'s mixture error also
minimize the exact weight slope \(L_{\rm exact}=(1-\mu(b))^{-1/2}\)
(reaching \(\csc(\pi/(2m))\) on \(m\) equally spaced lines).

\begin{corollary}[A finite test of the half-turn]\label{cor:slope}
Put \(t=\pi/(2m)\) for \(m\ge2\) and test planar lines at angles
\(t+2it\) (\(0\le i<m\)) against one unit-capped square at \(x_i=u_i\)
in the Euclidean reading metric of page one. Then
\[
\boxed{\quad q(S_m,L_{\rm wt})=\sin^2(\beta-t),\qquad
     \beta=\arccos\min\{\cos t,\,L_{\rm wt}\sin(2t)/2\},\quad}
\]
with least zero-loss slope \(1/\sin t\) and non-commuting limits
\[
 \lim_{m\to\infty}\lim_{L_{\rm wt}\to\infty}q(S_m,L_{\rm wt})=0,\qquad
 \lim_{L_{\rm wt}\to\infty}\lim_{m\to\infty}q(S_m,L_{\rm wt})=1.
\]
\end{corollary}
\begin{proof}
Repeating \(w_m=w_0\) at \(u_m=-u_0\) forces an adjacent sign change in
\(w_i\Tp u_i\). Writing \(d,s\) for the weight half-difference and
half-sum gives \(\|d\|_2^2+\|s\|_2^2\le1\) and
\(\|d\|_2\le L_{\rm wt}\sin(2t)/2\), so
\(\sqrt{1-e}\le\tfrac12|w_{i+1}\Tp u_{i+1}-w_i\Tp u_i|\le\|d\|_2\cos t+\|s\|_2\sin t\le\cos(\beta-t)\).
Placing unit weights equally spaced from \(\beta\) to \(\pi-\beta\)
gives angular errors at most \(\beta-t\), with equality at the
ends. All weight distances are at most \(2\cos\beta\) and all distinct
reading distances at least \(\sin(2t)\), giving the required slope.
\end{proof}

\section{When can a library of fingerprints supply the weights?}\label{sec:literature}

On page one, models supplied the entries of a table. Can the table
supply the weights of a model?

The Model Atlas~\cite{horwitz2025atlas} traces relationships such
as fine-tuning. Models can also be neighbors in behavior
(Section~\ref{sec:calibration}) without sharing a training history.

Choosing the nearest model can make the answer jump. Averaging nearby
answers requires running several models. With a common architecture,
can one set of averaged weights do the job? Theorem~\ref{thm:muat}
tests all mixtures for a universal guarantee. Here only neighbors
need to mix. Each example keeps the same weights in every group.

\resultparagraph{cl:library}{From nearby readings to a rule on all readings.}
Take the compact problem of Section~\ref{sec:errors} and suppose each
\(W_R\) is a convex subset of a normed space. For \(t>0\) choose finitely many
examples \((y_i,b_i)=(Oj_i,T_{j_i})\) so that every task \(j\) has
an example with \(d_Y(Oj,y_i)<t\) and \(\|T_j-b_i\|<t\).
Join \(i,j\) if \(d_Y(y_i,y_j)\le 2t\). Each nonempty clique \(C\)
(all pairs joined) gives a simplex \(\Delta_C\), as in the
Vietoris--Rips construction~\cite{adamaszekadams}. Include singletons
and allow repeated readings. Choose one model for the library and one
weight vector per example. Put
\[
 A_t=\inf_{R\in\RR,\,w_i\in W_R}
      \max_{\substack{C,\,i\in C\\p\in\Delta_C}}
      \left\|R\left(\sum_{l\in C}p_lw_l\right)-b_i\right\|.
\]
For any sequence of such libraries, even with ambiguous fingerprints,
\[
 \boxed{\sel\le A_t+t,\qquad \lim_{t\downarrow0}A_t=\sel.}
\]
\begin{proof}
At reading \(y\), average the weights in proportion to
\((t-d_Y(y,y_i))_+\). The active examples form a clique. For every
task at \(y\) some active example has target within \(t\) of the
requested one. The triangle inequality gives the bound upon taking
infima.

Conversely, fix one \(R\) and a continuous rule \(H\) within any
slack of \(\sel\). Set \(w_i=H(y_i)\). In a clique each average lies
within \(\omega_H(2t)\) of every \(w_i\) there, where \(\omega_H\)
is the uniform modulus of \(H\). If the corresponding outputs stayed
apart along a sequence \(t\downarrow0\), compactness of \(H(Y)\)
would give a convergent subsequence of the \(w_i\). The averages would
have the same limit, contradicting continuity of \(R\). Take the limit
superior, then let the slack vanish.
\end{proof}

\paragraph{When does blending weights reproduce a blend of answers?}
When \(T_j=f(Oj)\), compactness makes \(f\) uniformly continuous.
Replace \(b_i\) in the test by the blend \(\sum_{l\in C}p_l b_l\)
and call the result \(B_t\). The change is at most \(\omega_f(2t)\),
so \(B_t\to\sel\) too. In fact the same averaging rule gives
\(\sel\le B_t+\omega_f(t)\), since each active target is within
\(\omega_f(t)\) of the requested one. Unlike isolated tests in
Theorem~\ref{thm:order}, the library tests entire blends. Coverage
of the reading--target pairs is a hypothesis.

\paragraph{One missing edge.}
For the planar squares the variance bound in Theorem~\ref{thm:sign}
uses only pairs in a clique. Its converse tests one edge at a time.
Thus on the neighbor graph, including self-pairs,
\[
 B_t=\tfrac14\min_{v_i=\pm u_i}\max_{i\sim j}\|v_i-v_j\|_2^2 .
\]
Take \(m\ge4\) equally spaced lines with step \(s=\pi/m\) around
the half-turn and \(t=\tfrac23\sin s\). By page one both distances
are sines of acute angular differences. Since
\(\sin(s/2)<t\) and \(\sin s<2t<\sin(2s)\), the samples cover and
only consecutive lines are joined, including the closing edge.
Each edge alone costs \(\sin^2(s/2)\), tending to zero. Together
they cost \(\cos^2(s/2)\), tending to one. Following the short turns
brings the first arrow back reversed, forcing one long chord.

Delete the closing edge and the short choices agree along the whole
path. On a quarter-turn with \(s=\pi/(2(m-1))\) the graph is already
a path. The cost is \(\sin^2(s/2)\), tending to zero.
The unused chord of Section~\ref{sec:orient} never enters the test.

\paragraph{Verification.}
See \href{https://github.com/maximus-powers/muat}{\texttt{github.com/maximus-powers/muat}}
for build instructions and Lean formalizations~\cite{lean,mathlib}. The
formalizations cover the mixture criteria with slack, the
fixed-slope recovery optimum, affine selection, Theorem~\ref{thm:three}
via Borsuk--Ulam~\cite{hamsandwich}, the spherical-section loss bound,
the all-lines extra-reading threshold \(1\le m\le n\) and division-free
construction of Theorem~\ref{thm:readings}, the noisy singular-mode
threshold, richer-versus-coarser fingerprint savings, and the two weight
bounds of Proposition~\ref{prop:replace} with equality.
Claim~\ref{cl:library} is proved here on paper.

\renewcommand*{\bibfont}{\normalfont\small\linespread{.938}\selectfont}
\ifdefined\AtNextBibliography
\AtNextBibliography{\setlength{\itemsep}{0pt plus .2pt}}
\fi
\clearpage
\section{What can be decided before training?}\label{sec:before}

Specify the use, the tolerance and the order of decisions. Check
whether the panel separates the necessary pairs, which answers the
model can express and whether its weights can follow the fingerprint.
Fix their sensitivity before choosing a finite test.

\paragraph{Buy another probe or widen the model?}
Approximate \(\alpha Px\) by \(UVx\) on the unit ball in \(\R^8\) in
worst Euclidean error, with \(\|UV\|_{\op}\le0.9\), exact \(P=uu\Tp\),
noisy gain \(\alpha,t\in[0,1]\), \(|\alpha-t|\le0.1\), and four designed continuous scalar
readings of \(u\). Can width four meet tolerance \(0.15\) on every line?

\begin{center}
\small
\begin{tabularx}{\linewidth}{@{}l@{\quad}>{\raggedright\arraybackslash}p{.37\linewidth}@{\quad}>{\raggedright\arraybackslash}X@{}}
\toprule
Error & What to check in \eqref{eq:three} & Four rows, four extra readings\\
\midrule
\(\Eo\) & Can one answer fit all subjects at the same reading?
& At \(t=0.1\), gains \(0\) and \(0.2\) differ by \(0.2\) at \(x=u\).
Predicting \(t\) attains \(0.1\).\\\addlinespace[4pt]
\(\Er\) & Can the model realize that answer? Check span and cap
(Theorems~\ref{thm:size} and~\ref{thm:three}).
& Clipping \(t\) at \(0.9\) keeps error \(0.1\). One row suffices per line.\\\addlinespace[4pt]
\(\Es\) & Do feasible weights admit one continuous rule?
(Theorem~\ref{thm:readings}, Lemma~\ref{lem:resource})
& Since \(4+(4-1)=7<8\), error is \(1\).
A fifth row or a fifth signed probe restores \(0.1\).\\
\bottomrule
\end{tabularx}
\end{center}

A fifth probe computed from \(P\) saves nothing. Without signed
readings, eight rows suffice. So does returning the full matrix
\(\min(t,0.9)P\), or switching between two four-row rules before
\(x\) arrives.

\paragraph{What follows for weight-space learning?}
I asked when a fingerprint can stand in for the model that made it.
The answer depends on which distinctions the task requires.
Wherever probes have a common meaning, behavioral fingerprints give
models across architectures a common coordinate system. The same row
can locate a model, reveal which readouts transfer, or supply the data
for an edit. In a library of such rows, the neighbors needed for search
determine which mixtures to test for reconstruction (Claim~\ref{cl:library}).
A construction proves feasibility under its hypotheses. A lower bound
above tolerance rules it out regardless of training. Learning a feasible
rule from examples is a further question.

Return to the two probes on page one. They recover every ordinary
output and the entire hidden Gram kernel. One signed probe at \(e_1\)
resolves the intervention without saving a row. A second square restores
continuous reconstruction without revealing the sign. Two signed probes
solve both.

The first question is what the fingerprint must distinguish. The second
is what a continuous choice of weights must remember.

%% file: mean-figure.tex
\begin{figure}[H]
\centering
\ifdefined\pdfxform
\begin{adjustbox}{max width=\linewidth}
\begin{tikzpicture}[x=1cm,y=1cm,>=stealth,line join=round,font=\small]
  \begin{scope}[shift={(0,0)}]
    \def\xs{7.8}
    \def\ys{3.2}
    \draw[black!22] (0,\ys) -- ({0.64*\xs},\ys);
    \draw[black!14] (0,{0.5*\ys}) -- ({0.64*\xs},{0.5*\ys});
    \fill[black!10] (0,0) rectangle ({0.125*\xs},\ys);
    \foreach \p/\s in {0/0,0.125/{\tfrac18},0.25/{\tfrac14},0.5/{\tfrac12}} {
      \draw ({\p*\xs},0) -- ++(0,-0.08) node[below=2pt] {\(\s\)};
    }
    \draw[->] (0,0) -- ({0.67*\xs},0) node[below=4pt] {\(|u_1|\)};
    \draw[->] (0,0) -- (0,{1.16*\ys}) node[above] {Loss};
    \node[left] at (0,\ys) {\(1\)};
    \node[left] at (0,{0.5*\ys}) {\(\tfrac12\)};
    \draw[very thick] plot[domain=0:0.5,samples=50] ({\x*\xs},{(1-(\x/0.5)^2)*\ys}) -- ({0.635*\xs},0);
    \draw[very thick,dashed] plot[domain=0:0.25,samples=40] ({\x*\xs},{(1-(\x/0.25)^2)*\ys});
    \draw[very thick,densely dotted] plot[domain=0:0.125,samples=40] ({\x*\xs},{(1-(\x/0.125)^2)*\ys});
    \fill (0,\ys) circle (2.2pt);
    \foreach \vx in {0.20,0.31,0.40,0.48,0.56,0.62} {
      \filldraw[fill=white,thick] ({\vx*\xs},0) circle (2.2pt);
    }
    \draw[->,very thick] ({0.42*\xs},{0.26*\ys}) -- (0.10,{0.26*\ys});
    \node[font=\scriptsize\bfseries,fill=white,inner sep=1.5pt,anchor=west] at ({0.15*\xs},{0.36*\ys}) {a path through \(u_1=0\)};
    \node[font=\scriptsize,fill=white,inner sep=1.2pt,anchor=west] at ({0.20*\xs},{0.12*\ys}) {checks for \(\tau=1/8\)};
    \node[font=\footnotesize] at (6.35,3.12) {\(\tau\)};
    \node[font=\footnotesize] at (7.28,3.12) {Mean};
    \node[font=\footnotesize] at (8.25,3.12) {Worst};
    \draw[thin] (5.50,2.78) -- (8.80,2.78);
    \foreach \y/\t/\m in {2.28/2/3,1.50/4/6,0.72/8/12} {
      \node[font=\footnotesize] at (6.35,\y) {\(\tfrac{1}{\t}\)};
      \node[font=\footnotesize] at (7.28,\y) {\(\tfrac{1}{\m}\)};
      \node[font=\footnotesize] at (8.25,\y) {\(1\)};
    }
    \draw[very thick] (5.50,2.28) -- (5.95,2.28);
    \draw[very thick,dashed] (5.50,1.50) -- (5.95,1.50);
    \draw[very thick,densely dotted] (5.50,0.72) -- (5.95,0.72);
    \node[font=\footnotesize\bfseries] at (4.25,-1.05) {(a) Loss for three choices of \(\tau\)};
  \end{scope}

  \begin{scope}[shift={(11.55,2.85)}]
    \def\rzero{0.34}
    \def\rmax{0.80}
    \draw[black!22,thin] (0,0) circle (\rmax);
    \draw[dashed,thin,black!50] (0,0) circle (\rzero);
    \draw[line width=1.8pt,black!35,domain=0:360,samples=90]
      plot (\x:{\rzero + (\rmax-\rzero)*cos(\x-25)*cos(\x-25)}) -- cycle;
    \draw[thick,dashed,domain=0:360,samples=90]
      plot (\x:{\rzero + (\rmax-\rzero)*cos(\x-25)*cos(\x-25)}) -- cycle;
    \node[font=\scriptsize\bfseries] at (0,-1.02) {\(|u_1|\ge\tau\), error \(0\)};
  \end{scope}

  \begin{scope}[shift={(11.55,0.58)}]
    \def\rzero{0.34}
    \def\rmax{0.80}
    \draw[black!22,thin] (0,0) circle (\rmax);
    \path[fill=black!10,even odd rule]
      plot[domain=0:360,samples=90] (\x:{\rzero + (\rmax-\rzero)*cos(\x-25)*cos(\x-25)}) -- cycle
      (0,0) circle (\rzero);
    \path[pattern=north east lines,pattern color=black!40,even odd rule]
      plot[domain=0:360,samples=90] (\x:{\rzero + (\rmax-\rzero)*cos(\x-25)*cos(\x-25)}) -- cycle
      (0,0) circle (\rzero);
    \draw[very thick,domain=0:360,samples=90]
      plot (\x:{\rzero + (\rmax-\rzero)*cos(\x-25)*cos(\x-25)}) -- cycle;
    \draw[very thick,dashed] (0,0) circle (\rzero);
    \node[font=\scriptsize\bfseries,fill=white,inner sep=1pt] at (0,0) {\(w=0\)};
    \node[font=\scriptsize\bfseries] at (0,-1.02) {\(u_1=0\), error \(1\)};
    \node[font=\footnotesize\bfseries] at (0,-1.63) {(b) Output fingerprints};
  \end{scope}
\end{tikzpicture}
\end{adjustbox}
\else
\includegraphics[width=\linewidth]{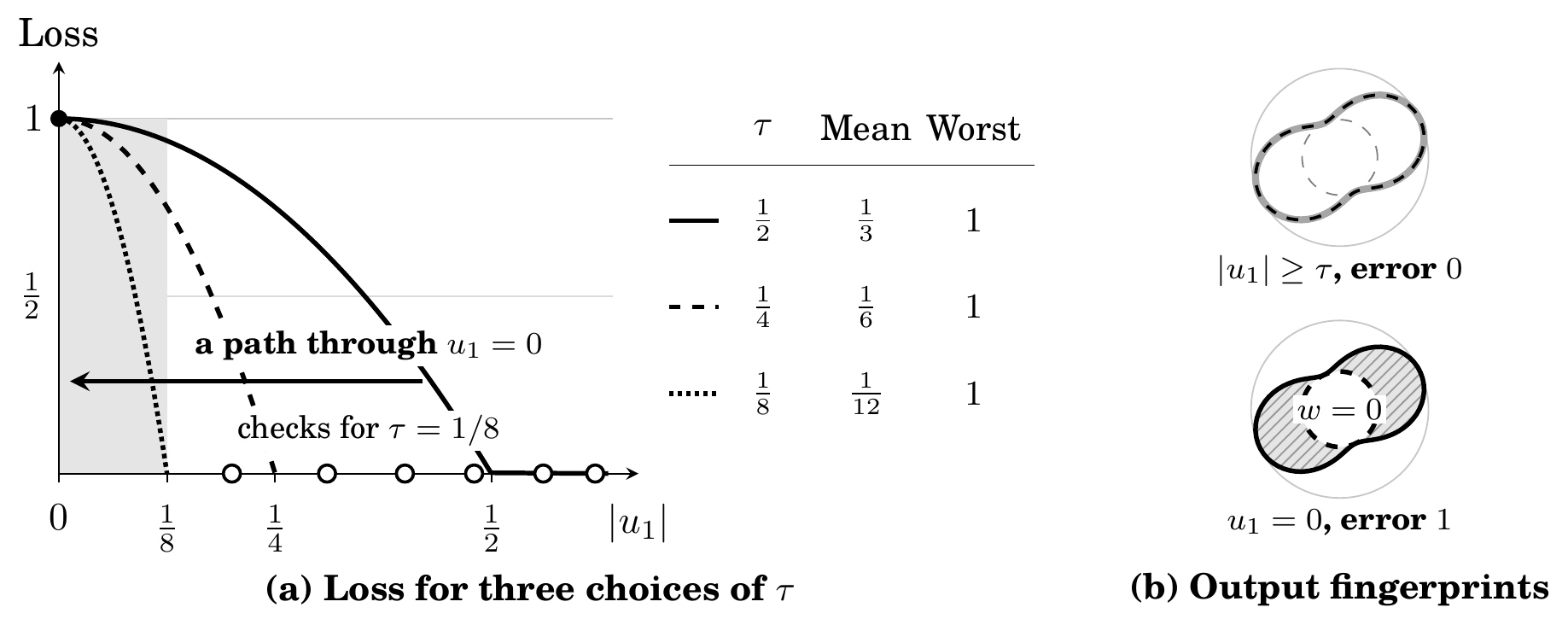}
\fi
\caption{One row on uniform lines in three dimensions.
(a) The loss \((1-|u_1|^2/\tau^2)_+\) peaks at one for every
\(\tau\). The marked samples miss all errors of the dotted curve.
(b) For this rule the generated row is exact outside the band and
zero at its center.}\label{fig:mean}
\end{figure}

%% file: weights.tex
\section{Weights for editing and constrained reconstruction}\label{app:weights}
For exact probes the same mesh works for both edits in Figure~\ref{fig:lift}.
Let \(m\ge1\) be an integer and \(h=1/m\). Interpolate the square on
\([-1,2]\) and the reciprocal on \([1,2]\) by their chords on a grid
of spacing \(h\). Denote the interpolants by \(S_m\) and \(D_m\).
A continuous linear spline is its initial affine piece plus one hinge
\(\s(x-t)\) at each interior knot \(t\), multiplied by the change of
slope there. This gives a ReLU implementation. Identity wires may use
\(\s(x)-\s(-x)\).

On a cell \([l,r]\) at \(z\) the chord errors are \((z-l)(r-z)\) and
\((z-l)(r-z)/(lrz)\), respectively. Both lie in \([0,h^2/4]\).
Hence for \(x,y\in[0,1]\),
\[
 M_m(x,y)=\frac{S_m(x+y)-S_m(x-y)}4
\]
has error at most \(h^2/16\) for \(xy\). The two errors are in the
same interval and are subtracted.

For the rays take \(\alpha=1+q\), \(d=D_m(\alpha)\in[1/2,1]\) and
\(\beta=d+M_m(v,d)\). The first slope is exact. The second satisfies
\[
 |\alpha\beta-(1+v)|
 \le \alpha(1+v)|d-1/\alpha|+\alpha h^2/16
 \le 9h^2/8\le 5h^2/4 .
\]
For the matrix model return \((v,q,M_m(q,v))\). Only the coefficient
of \(X_{11}\) changes, by at most \(h^2/16\le h^2/8\). Rectification is
\(1\)-Lipschitz and the corresponding input coordinates have magnitude
at most one, proving the uniform bounds.

\subsection*{Minimax reconstruction with two tied factors}
For the bilinear model in Proposition~\ref{prop:copy-edit}, the original
two-parameter family also attains the optimal error. Consider
the feasible rectangle
\([p-\alpha,p+\alpha]\times[q-\beta,q+\beta]\subset[0,1]^2\).
Here \(q\) denotes the midpoint of the second coordinate. Set
\[
       t=\frac{\sqrt{(2+p+q)^2+4\alpha\beta}-(2+p+q)}2,
       \qquad U=p+t,\qquad V=q+t .
\]
Then \(0\le t\le\alpha\beta/2\le\min(\alpha,\beta)\). The choice is
continuous in the rectangle endpoints. It equates \((1+U)(1+V)\)
to the mean of \((1+u)(1+v)\) at the lower and upper corners.

To check optimality, write \(a=(p-\alpha)(q-\beta)\),
\(b=(p+\alpha)(q+\beta)\), and \(D=\alpha+\beta+(b-a)/2\).
The two corners evaluated on the all-ones matrix at zero offset force
error at least \(D\) for any common answer. At every input the error
of \(B_{U,V}\) is bounded by
\[
                    |U-u|+|V-v|+|UV-uv| .
\]
This expression is convex in either variable with the other fixed, so
its maximum is at a corner. At the lower and upper corners it is \(D\)
by the defining identity for \(t\). At either mixed corner the first two
terms sum to \(\alpha+\beta\), and \(a\le uv\le b-2t\). Indeed the
deficit from \(b\) is either \(2\alpha(q+\beta)\) or
\(2\beta(p+\alpha)\), each at least \(2t\). As
\(UV=(a+b)/2-2t\), the last term is at most \((b-a)/2\).
This proves the claim, including degenerate intervals. The loss in the example after
Proposition~\ref{prop:copy-edit} comes from multiplying the midpoints.
Tying the factors costs nothing here.